\documentclass[11pt]{article}

\usepackage[preprint]{acl}

\usepackage{times}
\usepackage{latexsym}

\usepackage[T1]{fontenc}
\usepackage[utf8]{inputenc}

\usepackage{microtype}

\usepackage{inconsolata}

\usepackage{graphicx}
\usepackage{subcaption}
\usepackage{array}
\usepackage{booktabs}
\usepackage{multirow}

\usepackage{amsmath}
\usepackage{amssymb}
\usepackage{mathtools}
\usepackage{amsthm}
\usepackage{bbm}
\usepackage{enumitem}

\usepackage{algorithm}
\usepackage{algorithmic}

\usepackage{xcolor}
\usepackage{pifont}

\theoremstyle{plain}
\newtheorem{theorem}{Theorem}[section]

\theoremstyle{definition}

\theoremstyle{remark}  
\newtheorem{remark}[theorem]{Remark}

\newcommand{\papertitle}{Fast Block Diffusion Training via Multi-Mask Context Sharing}
\newcommand{\name}{MMT}
\newcommand{\NAME}{Multi-Mask Training}

\title{\papertitle}

\author{
 \textbf{Tengyu Pan\textsuperscript{1}},
 \textbf{Weilin Zhao\textsuperscript{1}},
 \textbf{Yutao Sun\textsuperscript{1}},
 \textbf{Yanghao Li\textsuperscript{1,*}},
 \\
 \textbf{Jianyong Wang\textsuperscript{1,3}$^*$},
 \textbf{Xu Han\textsuperscript{1,2,3}}
\\
\textsuperscript{1}{Department of Computer Science and Technology, Tsinghua University, Beijing.}
\\
\textsuperscript{2}{Beijing National Research Center for Information Science and Technology.}
\\
\textsuperscript{3}Jiangsu Collaborative Innovation Center for Language Ability,
\\
Jiangsu Normal University, Xuzhou.
\\
{\tt pty23@mails.tsinghua.edu.cn}
}

\begin{document}
\maketitle
\footnotetext[1]{* indicates corresponding authors.}

\begin{abstract}
  Block Diffusion Language Models generate multiple blocks of text sequentially, while tokens within each block are denoised in parallel, enabling efficient parallel decoding.
  However, their training suffers from low computational utilization: each sample is duplicated into a clean context and a masked copy, yet only the masked portion contributes to the training loss, resulting in merely 50\% compute utilization.
  In this paper, we propose \textbf{\NAME{}} (\textbf{\name{}}), a simple yet effective training paradigm that significantly improves computational efficiency through context sharing.
  Our key idea is to generate $K$ different mask patterns for the same clean text and process them together in a single forward pass via a sparse attention mechanism, where each masked segment attends to the shared clean context while remaining isolated from other segments.
  In pretraining, our proposed approach yields better performance under matched compute, despite being exposed to fewer unique training instances.
  Under a matched-step protocol, \name{} maintains comparable downstream quality while improving training efficiency in AR-to-Diffusion adaptation.
  This reveals a compelling trade-off between data uniqueness and training efficiency in block diffusion models, demonstrating that the rich training signals from diverse mask samplings can effectively compensate for reduced exposure to unique data.
\end{abstract}

\section{Introduction}

\begin{figure}[t]
    \centering
    \includegraphics[width=0.47\textwidth]{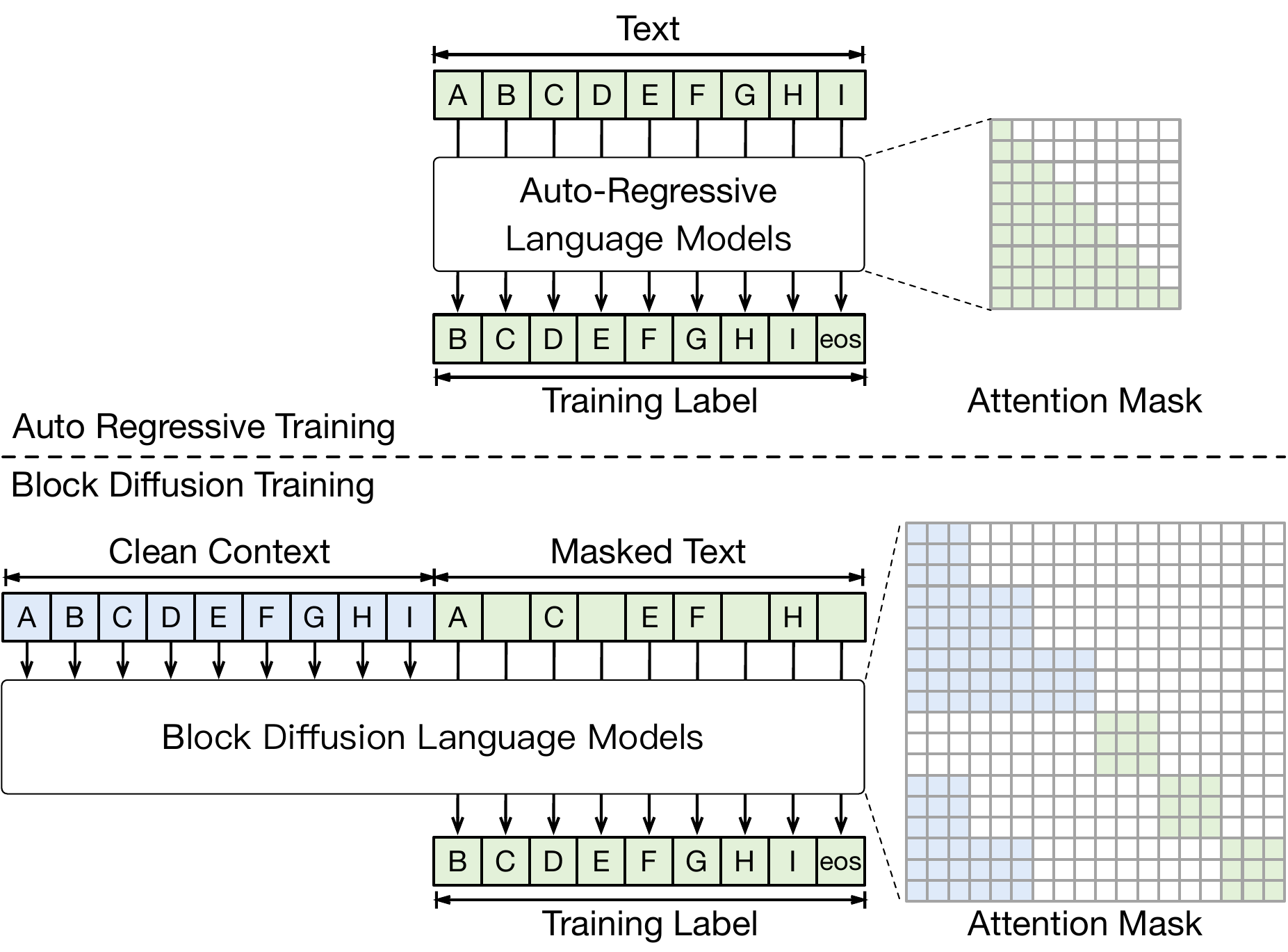}
    \caption{The training pattern of Auto-Regressive Language Models and Block Diffusion Language Models.}
    \label{fig:original_pattern}
\end{figure}

\begin{figure*}[t]
    \centering
    \includegraphics[width=0.95\textwidth]{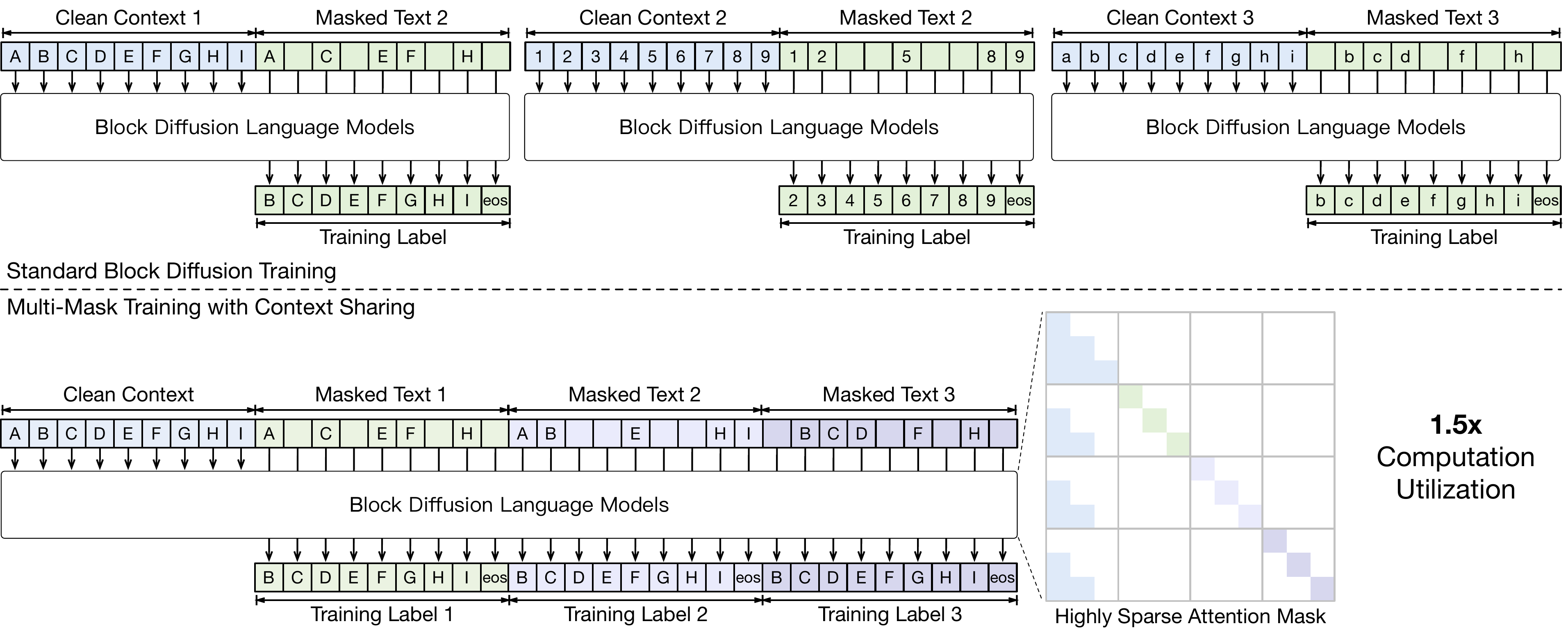}
    \caption{The training pattern of \name{} compared to the original training pattern of Block Diffusion Language Models, when the number of different mask patterns $K$ is $3$. MMT trains on fewer training instances but instead trains on more mask patterns.}
    \label{fig:method}
\end{figure*}

The success of Large Language Models~\citep{gpt3,foundation-model,PTMs-survey,gpt4} has been largely driven by autoregressive (AR) architectures.
However, their sequential, token-by-token generation paradigm imposes significant latency bottlenecks during inference.
Recently, Diffusion Language Models~\citep{llada,mercury,seeddiffusion,geminidiffusion} have emerged as promising alternatives.
By training the model to generate tokens in parallel, these models offer a flexible trade-off between generation quality and inference speed.

Block Diffusion Language Models~\citep{bd3lms,fastdllmv2,sdar,nbdiff,llada2} further bridge the gap between autoregressive and diffusion paradigms.
These models decompose the generation process into sequential blocks, where tokens within each block are generated via diffusion while blocks themselves are produced autoregressively.
This hybrid formulation enables variable-length generation, supports KV caching across blocks, and allows parallel token sampling within each block, making it a compelling architecture for practical deployment.

Despite their promising inference properties, Block Diffusion Language Models suffer from a critical training inefficiency.
As illustrated in Figure~\ref{fig:original_pattern}, each training sample is duplicated into two copies: one serves as the clean context, while the other is masked and used for loss computation.
This duplication results in a mere 50\% computational utilization, as half of the forward pass is spent on the context that does not contribute to the training signal.
In contrast, autoregressive models achieve near-100\% utilization since every token contributes to the training loss.
Beyond the wasted FLOPs, this inefficiency also incurs substantial memory and I/O overhead: the clean context occupies precious GPU memory during forward and backward passes, yet contributes zero gradients to the model update.

In this paper, we propose \textbf{\NAME{} with context sharing} (\textbf{\name{}}), a simple yet effective training paradigm that significantly improves computational utilization through a carefully designed attention mechanism.
Our key insight is that instead of processing one mask pattern per sample, we can generate $K$ different mask patterns for the same clean text and process them together in a single forward pass.
As illustrated in Figure~\ref{fig:method}, by concatenating the shared clean prefix with $K$ masked suffixes and employing a \emph{context-sharing attention mask}, each masked segment attends to the clean context while remaining isolated from other segments.
The resulting attention mask is highly sparse and can be efficiently implemented with FlexAttention~\citep{flexattention}.
This design amortizes the cost of the clean context across $K$ independently masked contexts, improving the computational utilization from $50\%$ to $\frac{K}{1+K}$.
Such efficiency gain comes with a natural trade-off: under a fixed training compute budget, processing $K$ masked views jointly means seeing fewer \emph{unique} samples, which could potentially hurt model quality due to reduced data diversity.
A central question we investigate in this paper is therefore whether the efficiency gain brought by context sharing can \textbf{outweigh} this loss of sample diversity.
Our pretraining experiments show that \name{} achieves better model quality than the standard Block Diffusion training paradigm under matched compute, confirming that the efficiency gain not only compensates for but ultimately surpasses the cost of reduced data diversity.
Our AR-to-Diffusion adaptation experiments instead follow a matched-step protocol, under which $K=2$ achieves comparable downstream performance while requiring substantially less wall-clock training time.

Our contributions are summarized as follows:
\begin{itemize}[parsep=0pt,itemsep=3pt,topsep=0pt]
    \item We identify the low computational utilization in Block Diffusion training, where the clean context incurs computation but does not contribute to the loss.
    \item We propose \name{}, a multi-mask training paradigm with context sharing that processes multiple masked views of the same sample in a single forward pass via a specially designed sparse attention pattern.
    \item Experiments validate the effectiveness of \name{} in both pretraining and AR-to-Diffusion adaptation scenarios. In pretraining, our proposed method achieves consistent loss improvements under matched training compute. In AR-to-Diffusion adaptation, \name{} reaches the same generation quality with significantly less training time.
\end{itemize}

\section{Related Work}

\subsection{Diffusion Language Models}
Diffusion models have achieved remarkable success in continuous domains such as image and audio generation~\citep{sohl2015deep,ddpm,song2020score,dit}.
Recently, there has been growing interest in adapting diffusion-based methods to discrete text generation. Mercury~\citep{mercury}, Seed Diffusion~\citep{seeddiffusion}, and Gemini Diffusion~\citep{geminidiffusion} are industry-developed diffusion language models that demonstrate ultra-fast inference capabilities.
In the open-source community, early methods~\citep{li2022diffusion,lovelace2023latent,gong2022diffuseq,han2023ssd,strudel2022self,chen2022analog} apply continuous-space diffusion directly to language,
while more recent methods~\citep{hoogeboom2021argmax,hoogeboomautoregressive,he2023diffusionbert,loudiscrete,ou2024your,sahoo2024simple} leverage discrete diffusion to achieve better scalability and performance.
In this paper, we mainly focus on the discrete version, also known as \textbf{masked diffusion language models}.
LLaDA~\citep{llada} trains an 8B-scale masked diffusion language model from scratch, demonstrating competitive performance with autoregressive counterparts.
DREAM~\citep{dream} adapts pre-trained autoregressive models into diffusion language models through continued training.
These methods offer a promising alternative to autoregressive generation by enabling parallel token sampling, but they typically generate sequences of fixed length and lack the flexibility of variable-length generation.

\subsection{Block Diffusion Language Models}
Block Diffusion Language Models bridge the gap between autoregressive and diffusion paradigms by decomposing generation into sequential blocks.
\citet{ma2025dkv,wu2025fast} use approximate KV caching to make a diffusion language model generate block-by-block.
BD3-LMs~\citep{bd3lms} trains a native block diffusion language model from scratch.
Fast-DLLM v2~\citep{fastdllmv2} and SDAR~\citep{sdar} adapt pre-trained autoregressive models into block diffusion models, enabling efficient conversion of existing AR checkpoints.
LLaDA 2.0~\citep{llada2} scales block diffusion language models up to 100B parameters, demonstrating the scalability of this approach.
These models support variable-length generation, enable KV caching across blocks, and allow parallel token sampling within each block.
However, their training suffers from low computational utilization due to the context duplication, which our method addresses.

\subsection{Data Efficiency of Diffusion Language Models}
Recent studies~\citep{prabhudesaidiffusion,ni2025diffusion,ni2025training} have revealed that diffusion language models are ``super data learners'' that can extract more information from the same amount of training data through diverse mask patterns.
Another related approach is \emph{complementary masking}~\citep{fastdllmv2}, which uses an inverted mask paired with a standard mask to enhance data utilization.
However, these methods suffer from efficiency drawbacks.
The former relies on implicit accumulation of diversity over repeated epochs with single-mask sampling,
while the latter doubles the batch size and processes each corrupted sequence independently, failing to exploit the shared clean context.
In contrast, our method transforms this implicit benefit into an explicit, efficient training strategy.
By processing multiple mask patterns simultaneously with \textbf{context sharing}, we actively enforce diverse supervision within each step while eliminating the computational waste of encoding the same context repeatedly.

\section{Method}

\subsection{Preliminaries}

\paragraph{Notation.}
Let $\mathbf{x} = (x_1, \ldots, x_N)$ denote a sequence of $N$ tokens, $\mathtt{M}$ the special mask token, and $\theta$ the parameters of the language model.
Autoregressive and diffusion language models share the same Transformer architecture, differing only in their input representations and training objectives.

\paragraph{Autoregressive Language Models.}
Autoregressive (AR) language models are trained to minimize the negative log-likelihood of the sequence:
\begin{equation}
    \mathcal{L}_{\text{AR}} = -\mathbb{E}_{\mathbf{x} \sim \mathcal{D}} \left[ \sum_{i=1}^{N} \log p_{\theta}(x_i \mid x_{<i}) \right].
\end{equation}

\paragraph{Masked Diffusion Language Models.}
Masked diffusion language models (MDLMs)~\citep{llada} define a discrete diffusion process over token sequences.
Let $t\sim\mathcal{U}(0,1)$ denote a noise level, and let
$\mathbf{x}^t$ denote the corrupted sequence obtained by independently
masking each token $x_i$ with probability $t$.
Formally, for each position $i$:
\begin{equation}
    x_i^{t} =
    \begin{cases}
        \mathtt{M} & \text{with probability } t, \\
        x_i & \text{otherwise}.
    \end{cases}
\end{equation}
The model is trained to predict the original tokens from the corrupted sequence:
\begin{equation}
\begin{aligned}
&\mathcal{L}_{\mathrm{MDLM}}
=
-\mathbb{E}_{t,\mathbf{x},\mathbf{x}^{t}}
\left[
\frac{1}{t}
\sum_{i=1}^{N}
\mathbb{I}\!\left[x_i^{t}=\mathtt{M}\right]
\ell_{\theta,i}^{\mathrm{MDLM}}(t)
\right], \\
&\ell_{\theta,i}^{\mathrm{MDLM}}(t)
=
\log p_{\theta}
\left(
x_i
\,\middle|\,
\mathbf{x}^{t}
\right).
\end{aligned}
\label{eq:mdlm_loss}
\end{equation}

\paragraph{Block Diffusion Language Models.}
Block diffusion language models (BDLMs)~\citep{bd3lms} extend MDLMs by
partitioning the sequence into contiguous blocks of size $B$.
The sequence is divided into $N_b=N/B$ blocks,
$\mathbf{x}=(\mathbf{b}_1,\ldots,\mathbf{b}_{N_b})$.
During training, each block $r\in\{1,\ldots,N_b\}$ is assigned an
independently sampled noise level $t_r\sim\mathcal{U}(0,1)$.
Tokens within $\mathbf{b}_r$ are then masked independently with probability
$t_r$, while the causal structure across blocks is maintained.
For each token $x_i$, let
$j=\lceil i/B\rceil$
denote its block index in the following objective:

\begin{equation}
\begin{aligned}
&\mathcal{L}_{\mathrm{BDLM}}
=
-\mathbb{E}_{\boldsymbol{t},\mathbf{x},\mathbf{x}^{\boldsymbol{t}}}
\left[
\sum_{i=1}^{N}
\frac{
\mathbb{I}\!\left[x_i^{\boldsymbol{t}}=\mathtt{M}\right]
}{
t_j
}
\ell_{\theta,i}^{\mathrm{BDLM}}(t_j)
\right], \\
&
\ell_{\theta,i}^{\mathrm{BDLM}}(t_j)
=
\log p_{\theta}
\left(
x_i
\,\middle|\,
\mathbf{b}_{<j},
\mathbf{b}_{j}^{t_j}
\right).
\end{aligned}
\label{eq:bdlm_loss}
\end{equation}

where $\mathbf{b}_{<j}$ denotes the clean preceding blocks in $\mathbf{x}$, and $\mathbf{b}_{j}^{t}$ denotes the noisy version of the $j$-th block in $\mathbf{x}^{t}$. The specialized attention mask used for BDLM training is illustrated in Figure~\ref{fig:original_pattern}.

\subsection{\name{}: \NAME{}}
\label{sec:method_ours}

\paragraph{Training formulation.}
Given a clean sequence $\mathbf{x}$, \name{} shares this clean sequence as the common context and generates $K$ corrupted sequences for denoising training.
For each view $k\in\{1,\ldots,K\}$, we independently sample block-wise noise levels $\boldsymbol{t}_k = (t_k^1, \dots, t_k^{N_b})$, where $t_k^j\sim\mathcal{U}(0,1)$ is the noise level assigned to block $j$.
The corresponding corrupted sequence $\mathbf{x}^{\boldsymbol{t}_k}$ is generated by masking each token $x_i$ (where $j=\lceil i/B \rceil$) with probability $t_k^j$.
The training objective averages the denoising losses over these $K$ noised views:
\begin{equation}
\begin{aligned}
&\mathcal{L}_{\mathrm{MMT}}
=
\mathbb{E}_{\mathbf{x},\{\boldsymbol{t}_k\}_{k=1}^{K},\{\mathbf{x}^{\boldsymbol{t}_k}\}_{k=1}^{K}}
\left[
\frac{1}{K}
\sum_{k=1}^{K}
\mathcal{J}_{k}(\mathbf{x})
\right], \\
&\mathcal{J}_{k}(\mathbf{x})
=
-\sum_{i=1}^{N}
    \frac{
    \mathbb{I}\!\left[x_i^{\boldsymbol{t}_k}=\mathtt{M}\right]
    }{
    t_k^j
    }
    \ell_{\theta,i}^{\mathrm{BDLM}}(t_k^j).
\end{aligned}
\label{eq:mmt_loss}
\end{equation}
where the expectation is taken over $\mathbf{x}$, the block-wise noise levels $\{\boldsymbol{t}_k\}_{k=1}^{K}$, and the corresponding corrupted sequences $\{\mathbf{x}^{\boldsymbol{t}_k}\}_{k=1}^{K}$.

\begin{algorithm}[t]
\caption{\name{} Training}
\label{alg:mmt}
\begin{algorithmic}[1]
\REQUIRE Model $p_\theta$, dataset $\mathcal{D}$, number of mask pairs $K/2$, block size $B$
\FOR{each training iteration}
    \STATE Sample minibatch $\{\mathbf{x}\}$ from $\mathcal{D}$
    \STATE \textcolor{brown}{\textit{// Generate K/2 complementary mask pairs}}
    \FOR{$v = 1$ to $K/2$}
        \STATE Sample noise $\boldsymbol{t}_v \sim \mathcal{U}(0, 1)^{N/B}$
        \STATE Sample $\mathbf{m}_v \in \{0,1\}^N$, with $m_{v,i} \sim \text{Bernoulli}(t_v^{\lceil i/B \rceil})$
        \STATE $\mathbf{x}^{\boldsymbol{t}_v} \gets \mathbf{x} \odot (1 - \mathbf{m}_v) + \mathtt{M} \odot \mathbf{m}_v$
        \STATE $\bar{\mathbf{x}}^{\boldsymbol{t}_v} \gets \mathbf{x} \odot \mathbf{m}_v + \mathtt{M} \odot (1 - \mathbf{m}_v)$
    \ENDFOR
    \STATE \textcolor{brown}{\textit{// Construct input with shared clean context}}
    \STATE $\mathbf{X} \gets \text{Concat}(\mathbf{x}, \mathbf{x}^{\boldsymbol{t}_1}, \bar{\mathbf{x}}^{\boldsymbol{t}_1}, \ldots, \mathbf{x}^{\boldsymbol{t}_{K/2}}, \bar{\mathbf{x}}^{\boldsymbol{t}_{K/2}})$
    \STATE Construct block-wise attention mask $\mathbf{M}$ according to Eq.~(\ref{eq:attn_mask})
    \STATE \textcolor{brown}{\textit{// Forward and backward pass}}
    \STATE Compute denoising loss $\mathcal{L}_{\text{\name{}}}$ on $\mathbf{X}$
    \STATE Update $\theta$ via gradient descent on $\mathcal{L}_{\text{\name{}}}$
\ENDFOR
\end{algorithmic}
\end{algorithm}

\paragraph{Context-sharing attention mechanism.}
To enable efficient parallel training of all $K$ noised views while maintaining correct token visibility, we construct an attention mask $\mathbf{M} \in \{0, 1\}^{(K+1)N \times (K+1)N}$ over token indices.
We use $k = 0$ for the clean sequence $\mathbf{x}$ and $k \in \{1, \ldots, K\}$ to index the $K$ corrupted sequences $\mathbf{x}^{t_k}$.
Let $(k, i)$ denote the $i$-th token of the $k$-th sequence.
The attention mask entry $M^{(k,i)}_{(k',i')}$ determines whether token $(k,i)$ can attend to token $(k',i')$:
\begin{equation}
    M^{(k,i)}_{(k',i')} =
    \begin{cases}
        1, & \text{if } k' = 0 \text{ and } \lceil i' / B \rceil < \lceil i / B \rceil, \\
        1, & \text{if } k' = k \text{ and } \lceil i' / B \rceil = \lceil i / B \rceil, \\
        0, & \text{otherwise}.
    \end{cases}
\label{eq:attn_mask}
\end{equation}
This mask ensures that each masked context can attend to: (1) preceding blocks from the shared clean sequence, and (2) its own noisy block at the current position.
The efficient training mask of \name{} is illustrated in Figure~\ref{fig:method}.

\begin{table}[h]
\centering
\resizebox{\linewidth}{!}{
\begin{tabular}{l|ccc}
\toprule
 & AR & BDLM & \name{} (Ours) \\
\midrule
Non-attn & $2PN$ & $4PN$ & $(1+1/K) \cdot 2PN$ \\
Attn & $2N^2 Ld$ & $4N^2 Ld$ & $(1+1/K) \cdot 2N^2 Ld$ \\
\bottomrule
\end{tabular}
}
\caption{Average FLOPs per corrupted sequence. For \name{}, the cost is amortized over $K$ corrupted sequences, and $(1+1/K) \approx 1$ when $K$ is reasonably large.}
\label{tab:flops_comparison}
\end{table}

\begin{table*}[t]
    \centering
    \resizebox{\textwidth}{!}{
    \begin{tabular}{l c c *{7}{>{\centering\arraybackslash}p{1.5cm}} c}
    \toprule
    \multirow{2}{*}{$\boldsymbol{B}$} & \multirow{2}{*}{$\boldsymbol{K}$} & \textbf{ID (Val)} & \multicolumn{7}{c}{\textbf{OOD Datasets}} & \multirow{2}{*}{\textbf{Mean OOD}} \\
    \cmidrule(lr){3-3} \cmidrule(lr){4-10}
    & & SlimPajama & PTB & WikiText & LM1B & AG News & PubMed & LAMBADA & ArXiv & \\
    \midrule
    \multirow{3}{*}{16}
    & 1 & 2.544 {\color{gray}\scriptsize (baseline)} & 4.342 & 2.897 & 3.548 & 3.204 & 2.357 & 3.423 & 2.461 & 3.176 {\color{gray}\scriptsize (baseline)} \\
    & 2 & \textbf{2.515} {\color{teal}\scriptsize ($\downarrow$0.029)} & \textbf{4.275} & \textbf{2.865} & 3.501 & \textbf{3.152} & \textbf{2.330} & \textbf{3.383} & \textbf{2.439} & \textbf{3.135} {\color{teal}\scriptsize ($\downarrow$0.041)} \\
    & 4 & 2.529 {\color{teal}\scriptsize ($\downarrow$0.015)} & 4.278 & 2.885 & \textbf{3.500} & 3.159 & 2.344 & 3.383 & 2.455 & 3.144 {\color{teal}\scriptsize ($\downarrow$0.032)} \\
    \midrule
    \multirow{3}{*}{64}
    & 1 & 2.605 {\color{gray}\scriptsize (baseline)} & 4.198 & 2.897 & 3.550 & 3.258 & 2.414 & 3.431 & 2.498 & 3.178 {\color{gray}\scriptsize (baseline)} \\
    & 2 & \textbf{2.569} {\color{teal}\scriptsize ($\downarrow$0.036)} & 4.149 & 2.855 & 3.534 & 3.231 & \textbf{2.377} & 3.414 & \textbf{2.474} & 3.148 {\color{teal}\scriptsize ($\downarrow$0.030)} \\
    & 4 & 2.574 {\color{teal}\scriptsize ($\downarrow$0.031)} & \textbf{4.147} & \textbf{2.854} & \textbf{3.509} & \textbf{3.217} & 2.383 & \textbf{3.397} & 2.475 & \textbf{3.140} {\color{teal}\scriptsize ($\downarrow$0.038)} \\
    \bottomrule
    \end{tabular}
    }
    \caption{Performance comparison of NELBO pretraining at the 1028M scale across different block sizes $B$ and $K$ values. SlimPajama serves as the In-Domain validation set, while the remaining 7 datasets evaluate Out-of-Domain (OOD) generalization. The lowest NELBO in each column for a given block size is highlighted in bold.}
    \label{tab:pretrain_NELBO}
\end{table*}

\begin{figure*}[t]
\centering
\includegraphics[width=0.49\textwidth]{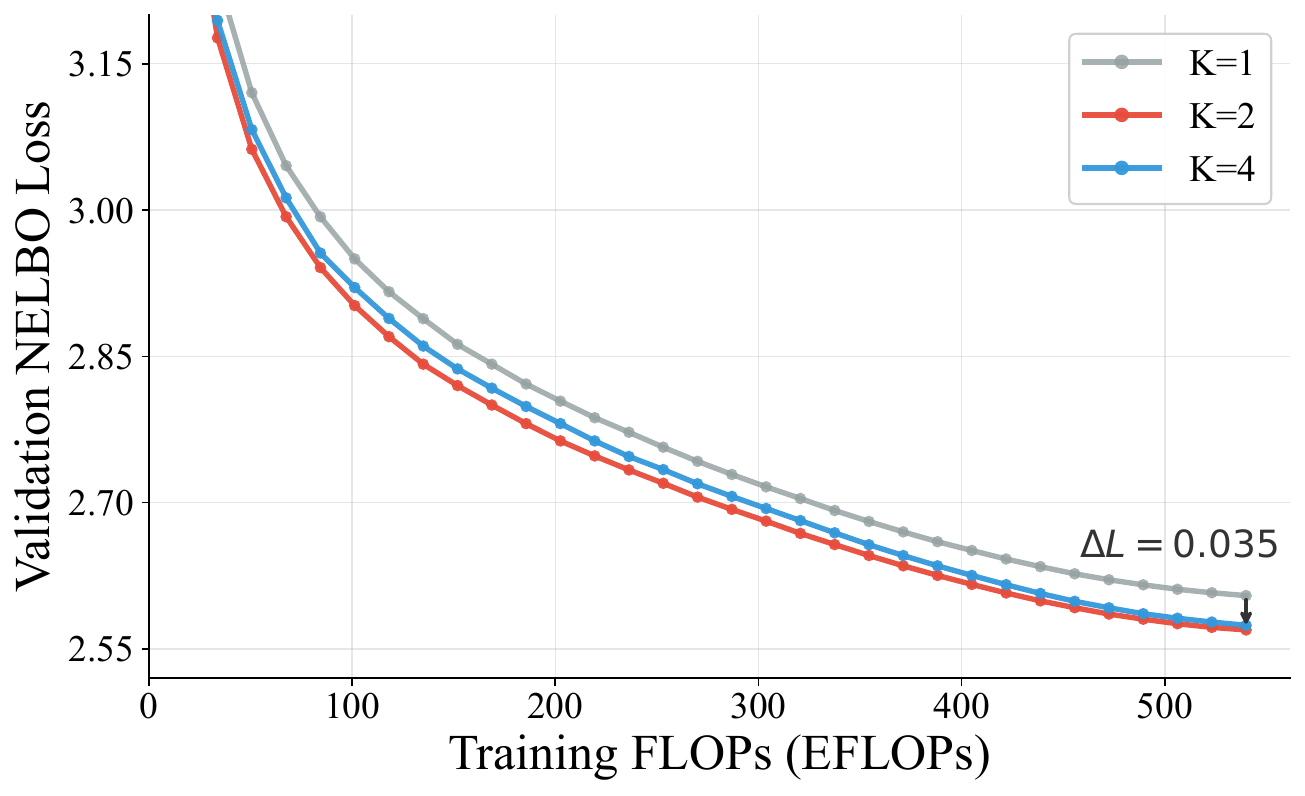}
\hfill
\includegraphics[width=0.49\textwidth]{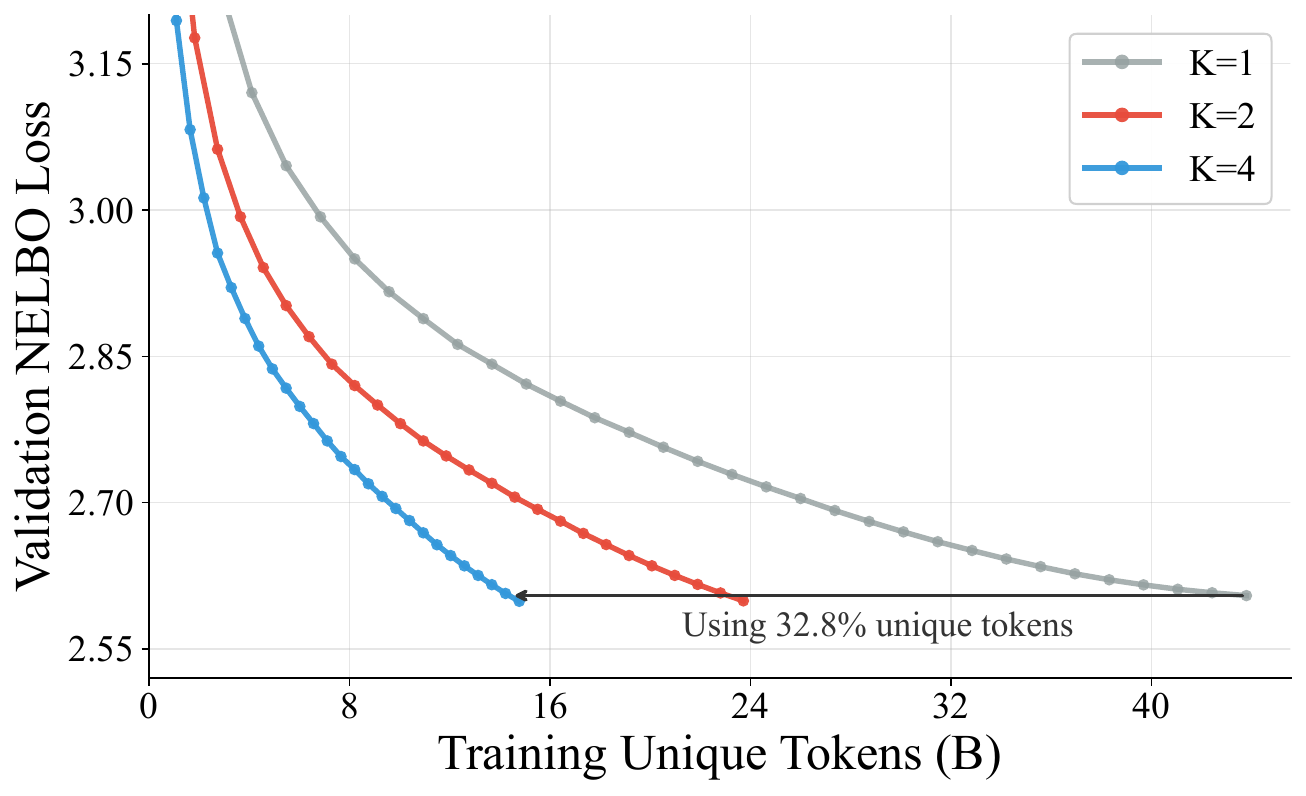}
\caption{NELBO on SlimPajama validation set throughout pretraining of the 1028M model with block size $B=64$, measured by training FLOPs (left) and consumed unique tokens (right). \name{} reaches lower NELBO under both metrics with multiple mask patterns, demonstrating improved compute and token efficiency from context sharing.}
\label{fig:pretrain_validation_nelbo}
\end{figure*}

\paragraph{Complementary masking via context sharing.}
We adopt the complementary masking strategy~\citep{fastdllmv2}.
Instead of independently sampling $K$ mask patterns, we sample $K/2$ pairs of complementary mask patterns.
Crucially, unlike prior implementations that double the context computation cost, our context-sharing paradigm allows us to process complementary masks against a single clean context representation.
This modification enables us to compute the paired loss jointly covering all tokens without normalization factors over individual noise levels. We provide the detailed formulation of the complementary masking objective in Appendix~\ref{app:complementary_masking}.

\paragraph{Training algorithm.}
We summarize the complete training procedure of \name{} in Algorithm~\ref{alg:mmt}.
By concatenating the shared clean context with $K$ complementary corrupted sequences and applying our specialized attention mask $\mathbf{M}$, we compute the denoising loss for all corrupted copies simultaneously in a single forward pass, achieving substantial efficiency gains.

\subsection{Computational Complexity Analysis}
\label{sec:complexity}

We analyze the computational complexity of different language modeling paradigms.
Let $N$ denote the sequence length, $P$ the non-embedding parameter count, $L$ the number of transformer layers, and $d$ the hidden dimension.

\paragraph{Per-token training cost.}
Following \citet{chen-etal-2025-cost}, the FLOPs required to process one token with effective context length $n$, defined as the number of key/value tokens visible to the query token under the attention mask, is
\begin{equation}
    C_{\text{token}}(n) = \underbrace{2P\vphantom{()}}_{\mathclap{\text{non-attn}}} + \underbrace{4n L d\vphantom{()}}_{\mathclap{\text{attn}}}.
\end{equation}

\paragraph{Autoregressive Transformers.}
For causal language models generating a sequence of length $N$, the total FLOPs is
\begin{equation}
\begin{aligned}
    C_{\text{AR}} &= \sum_{t=1}^{N} C_{\text{token}}(t) = 2PN + \sum_{t=1}^{N} 4t L d \\
    &= \underbrace{2PN\vphantom{()}}_{\mathclap{\text{non-attn}}} + \underbrace{2N(N+1) L d}_{\mathclap{\text{attn}}}.
\end{aligned}
\end{equation}

\paragraph{Block Diffusion Language Models.}
Block diffusion models partition the sequence into $N_b = N / B$ blocks.
At block $j$ of the clean sequence $\mathbf{x}$, the model attends to all $(j-1)B$ preceding tokens plus the current block of size $B$.
At block $j$ of the noisy sequence $\mathbf{x}^{t}$, the model attends to all $(j-1)B$ preceding clean tokens plus the current noisy block of size $B$.
That is, the $j$-th block of each sequence attends to $jB$ tokens.
The total FLOPs is
\begin{equation}
\begin{aligned}
    C_{\text{BDLM}} &= 2 \sum_{i=1}^{N} C_{\text{token}}((\lceil i/B \rceil)B) \\
    &= 2 \sum_{j=1}^{N_b} B \cdot C_{\text{token}}(jB) \\
    &= 2 [2P N_b B + 2 B^2 N_b(N_b+1) L d] \\
    &= 2\times \left[\hspace{0.2em}\underbrace{2PN\vphantom{()}}_{\mathclap{\text{non-attn}}} + \underbrace{2N(N+B) L d}_{\mathclap{\text{attn}}}\right].
\end{aligned}
\end{equation}

\paragraph{\name{} (Ours).}
Our context-sharing mechanism processes the clean context once and shares it across $K$ corrupted contexts.
We process $1+K$ sequences in total, where the $j$-th block of each sequence attends to $jB$ tokens.
The total FLOPs is
\begin{equation}
\begin{aligned}
    C_{\text{\name{}}} &= (1+K) \sum_{j=1}^{N_b} B \cdot C_{\text{token}}(jB) \\
    &= (1+K) \times \left[\hspace{0.2em}\underbrace{2PN\vphantom{()}}_{\mathclap{\text{non-attn}}} + \underbrace{2N(N+B) L d}_{\mathclap{\text{attn}}}\right].
\end{aligned}
\end{equation}
The amortized cost per corrupted sequence is
\begin{equation}
    \frac{C_{\text{\name{}}}}{K} = (1+1/K) \times \left[\hspace{0.2em}\underbrace{2PN\vphantom{()}}_{\mathclap{\text{non-attn}}} + \underbrace{2N(N+B) L d}_{\mathclap{\text{attn}}}\right].
\end{equation}

In typical training settings, the sequence length $N$ is at least 2048 or 4096, while the block size $B$ is usually set to small values such as 32 or 64~\citep{fastdllmv2}.
Since $B \ll N$, we have $N(N+B) \approx N^2$ and $N(N+1) \approx N^2$.
Table~\ref{tab:flops_comparison} summarizes the average training FLOPs per corrupted sequence under this approximation.
As shown, \name{} significantly improves FLOPs efficiency compared to block diffusion, which is a special case of our method with $K=1$.

\section{Experiment}

We conduct experiments in two training scenarios: pretraining block diffusion models from scratch and AR-to-Diffusion adaptation from a pretrained autoregressive model.

\subsection{Block Diffusion Model Pretraining}

For pretraining, we build upon the codebase of SMDM~\citep{smdm} and adapt it to the block diffusion setting. The vanilla single-mask ($K{=}1$) configuration serves as our baseline. \textbf{All pretraining comparisons use the same training-time budget for each choice of $K$ and block size $B$.}

\paragraph{Models.}

We train masked diffusion language models from scratch at scales up to 1028M parameters.
All models are trained on the SlimPajama~\citep{slimpajama} dataset.
We use a context length of 2048 tokens and fix the global batch size to 256 \emph{masked copies} per optimizer step; for $K>1$, this corresponds to fewer unique sequences because each sequence contributes multiple masked views.
We evaluate two block sizes, $B=16$ and $B=64$, to cover both fine- and coarse-grained diffusion blocks.
Additional optimization details are provided in Appendix~\ref{app:pretraining_details}.

\paragraph{Benchmarks.}

We evaluate the pretrained models by NELBO on both in-domain (ID) and out-of-domain (OOD) corpora. For the ID evaluation, we report NELBO on the held-out validation split of SlimPajama, which directly reflects how well the model fits the pretraining distribution. In parallel, following BD3-LMs~\citep{bd3lms}, we assess the zero-shot likelihood generalization of the same models on seven OOD datasets spanning a broad spectrum of textual genres beyond the training distribution. The detailed corpus list is provided in Appendix~\ref{app:pretraining_details}. Since the NELBO is an expectation over block-wise noise levels and mask patterns, all NELBO numbers reported in this paper are estimated with $10$ Monte Carlo samples per sequence.

\paragraph{Results.}
As shown in Table~\ref{tab:pretrain_NELBO}, across both block sizes, every $K>1$ configuration of \name{} improves over the baseline on the in-domain validation set as well as on the average OOD NELBO, confirming that context sharing brings consistent gains.
On OOD generalization, the best mean NELBO is attained by $K=2$ at $B=16$ and by $K=4$ at $B=64$.
We attribute this trend to the fact that a larger block size leaves more positions per sequence to be corrupted, providing more room for diverse mask patterns and thus benefiting more from a larger $K$.

To further examine the training dynamics, we uniformly sample $32$ checkpoints along the training trajectory and evaluate their NELBO on the SlimPajama validation set.
Figure~\ref{fig:pretrain_validation_nelbo} plots the $B=64$ trajectories against training FLOPs and unique tokens consumed (see Appendix~\ref{app:pretrain_validation_nelbo_bk16} for $B=16$).
The FLOPs comparison directly reflects real training cost, since equal FLOPs translate to equal wall-clock training time.
Under this matched-compute view, \name{} attains a lower NELBO than the $K=1$ baseline across all mask patterns, confirming that the efficiency gain from context sharing substantially outweighs the reduction in unique data exposure.
The unique-token view further shows that a single mask sample per sequence under-utilizes the supervisory signal in each sequence, and that drawing additional mask patterns yields substantially greater gains from the same unique data.

\begin{figure}[t]
\centering
\includegraphics[width=\linewidth]{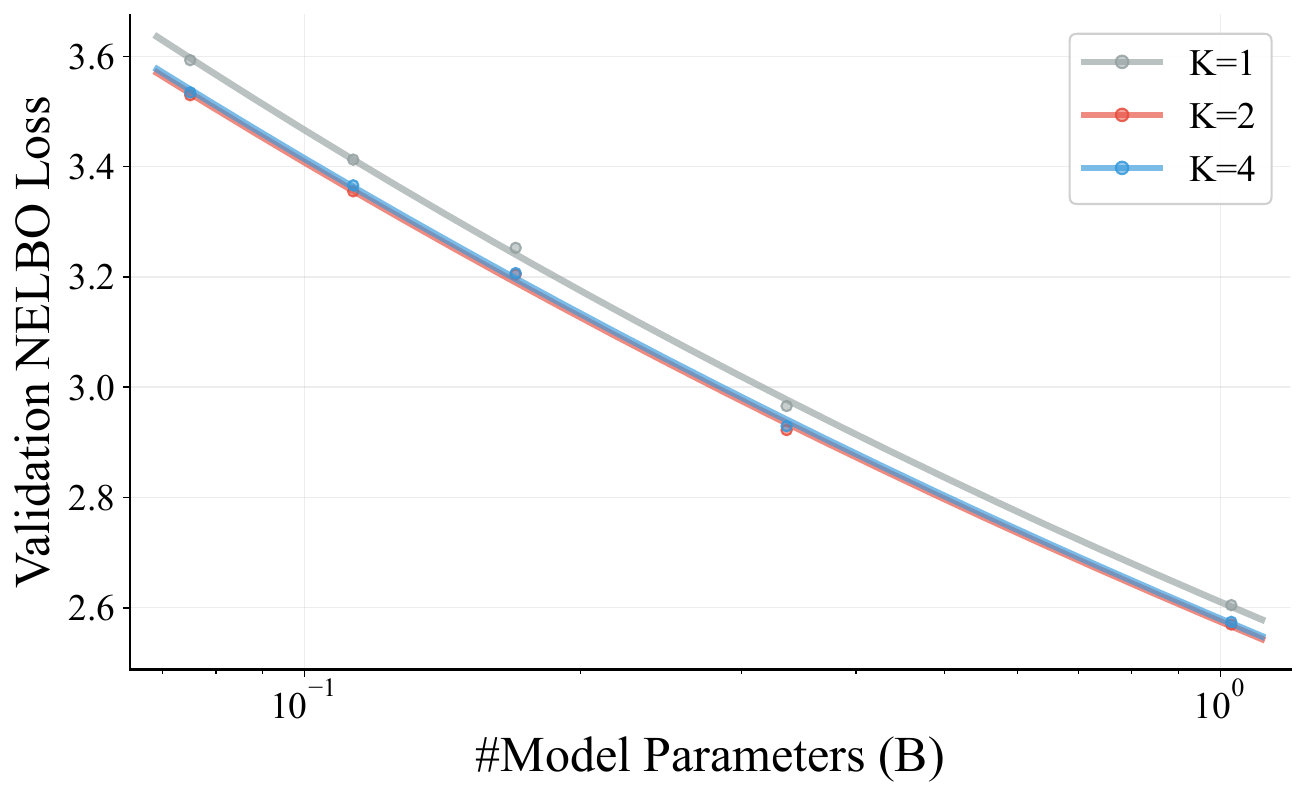}
\caption{SlimPajama validation loss across five model scales (75M, 113M, 170M, 336M, and 1028M parameters) for $K \in \{1, 2, 4\}$ at $B=64$. The improvement of \name{} ($K>1$) over the baseline persists consistently across all model scales.}
\label{fig:parameter_scaling}
\end{figure}

\paragraph{Scaling Across Model Sizes.}
As shown in Figure~\ref{fig:parameter_scaling}, across model sizes from 75M to 1028M, $K=2/4$ consistently outperform the baseline, and the gap does not shrink as the model grows.
This indicates that the benefit of context sharing is not tied to a particular scale but is a robust property of the multi-mask training paradigm.

\paragraph{Complementary Masking Ablation.}
We ablate complementary masking at the 336M scale by comparing independently sampled masks with complementary mask pairs for the same $K$.
As shown in Table~\ref{tab:complementary_masking_ablation}, complementary masking yields lower validation NELBO.
This motivates our use of even $K$ values in the main experiments, so that all mask patterns can be organized into complementary pairs.

\begin{table}[H]
\centering
\resizebox{\columnwidth}{!}{
\begin{tabular}{lcccc}
\toprule
\multirow{2}{*}{\textbf{Metric}} & \multicolumn{2}{c}{\textbf{$K=2$}} & \multicolumn{2}{c}{\textbf{$K=4$}} \\
\cmidrule(lr){2-3}\cmidrule(lr){4-5}
& \textbf{w/o CM} & \textbf{w/ CM} & \textbf{w/o CM} & \textbf{w/ CM} \\
\midrule
SlimPajama & 2.935 & 2.921 & 2.937 & 2.928 \\
Mean OOD & 3.510 & 3.508 & 3.509 & 3.498 \\
\bottomrule
\end{tabular}
}
\caption{Ablation of complementary masking (CM) at the 336M scale with block size $B=64$. Detailed per-dataset OOD results are provided in Appendix~\ref{app:complementary_masking_detailed}.}
\label{tab:complementary_masking_ablation}
\end{table}

\paragraph{Training Objective Ablation.}
We compare our default objective against the original block diffusion NELBO at the 336M scale with $B{=}64$ and $K{=}1$ in Table~\ref{tab:masking_ablation_main}.
\textbf{Original Block Diffusion NELBO} is the SMDM-style per-token NELBO estimator~\citep{smdm}, which importance-weights each masked token by $1/p_{\text{mask}}$.
Although this estimator is unbiased, the weight becomes very large when $t$ is small, leading to high-variance gradients and less stable optimization.
Our actual training objective is \textbf{Equal-weight CE}, the same objective as Fast-dLLM v2~\citep{fastdllmv2}: it removes the $1/p_{\text{mask}}$ importance weight and optimizes an equal-weight token-level cross-entropy over masked tokens.
As shown in Table~\ref{tab:masking_ablation_main}, this surrogate objective is more stable and achieves better NELBO, so we use Equal-weight CE as the default training objective in all main experiments.
Additional variants that stabilize or modify the original block diffusion NELBO are discussed in Appendix~\ref{app:detailed_ablation}.

\begin{table}[H]
    \centering
    \resizebox{0.99\columnwidth}{!}{
    \begin{tabular}{l c c}
    \toprule
    \multirow{2}{*}{\textbf{Method}} & \textbf{ID (Val)} & \multirow{2}{*}{\textbf{Mean OOD}} \\
    \cmidrule(lr){2-2}
    & SlimPajama & \\
    \midrule
    Equal-weight CE & \textbf{2.964} {\color{gray}\scriptsize (+0.000)} & \textbf{3.533} {\color{gray}\scriptsize (+0.000)} \\
    Original Block Diffusion NELBO & 3.032 {\color{purple}\scriptsize (+0.068)} & 3.601 {\color{purple}\scriptsize (+0.068)} \\
    \bottomrule
    \end{tabular}
    }
    \caption{Comparison between our training objective and the original block diffusion NELBO at the 336M scale ($B{=}64$, $K{=}1$). We report NELBO on the in-domain validation set and average across 7 OOD datasets. Detailed OOD results are provided in Appendix~\ref{app:detailed_ablation}.}
    \label{tab:masking_ablation_main}
\end{table}

\begin{table*}[t]
    \centering
    \resizebox{\textwidth}{!}{
    \begin{tabular}{l|ccccccc|cc}
    \toprule
    Method & GSM8K & MATH & MMLU & GPQA & IFEval & MBPP & HumanEval & Avg. & Time (h) \\
    \midrule
    Fast-dLLM v2 & 62.0 & 38.1 & 55.1 & 27.7 & 47.0 & 50.0 & 43.9 & 46.3 & - \\
    \midrule
    \name{}, $K$=1 & 69.96$_{\pm 0.34}$ & 41.43$_{\pm 0.36}$ & 51.80$_{\pm 0.14}$ & 26.00$_{\pm 0.81}$ & 61.17$_{\pm 1.25}$ & 48.82$_{\pm 1.22}$ & 41.08$_{\pm 2.44}$ & 48.61$_{\pm 0.13}$ & 29.67 \\
    \name{}, $K$=2 & 70.00$_{\pm 0.58}$ & 41.28$_{\pm 0.42}$ & 51.79$_{\pm 0.86}$ & 26.15$_{\pm 2.59}$ & 60.33$_{\pm 0.79}$ & 49.09$_{\pm 1.97}$ & 43.01$_{\pm 0.99}$ & 48.81$_{\pm 0.16}$ & 22.42 \\
    \name{}, $K$=4 & 69.44$_{\pm 0.81}$ & 40.73$_{\pm 0.14}$ & 51.19$_{\pm 0.49}$ & 26.95$_{\pm 1.07}$ & 59.81$_{\pm 0.50}$ & 46.33$_{\pm 1.23}$ & 42.15$_{\pm 0.92}$ & 48.09$_{\pm 0.14}$ & 18.80 \\
    \bottomrule
    \end{tabular}
    }
    \caption{Performance of \name{} under different numbers of mask patterns $K$ in the 1.5B AR-to-Diffusion setting. All \name{} variants use a matched-step protocol of 6,000 optimizer steps. Mean and standard deviation are computed across three seeds, after averaging the final 10 checkpoints of each run. Per-seed results are in Appendix~\ref{app:multiseed_sft_results}. Fast-dLLM v2 results are cited from \citet{fastdllmv2}, retaining their reported single-decimal precision.}
    \label{tab:ar2diff_main_results}
\end{table*}

\subsection{Speedup Analysis}
\label{sec:speedup}

\paragraph{Setup.}
We benchmark our largest pretraining setup, a 1028M-parameter model with $B=64$, on $8$ A800-80GB GPUs with FSDP ZeRO-3 and bfloat16.
Each optimizer step processes a global batch of $256$ \emph{masked copies}, with the per-device batch of $32$ split via gradient accumulation into $32/\mu$ micro-batches of size $\mu$ (also in masked copies).
We report $\mu=8$, the largest value that fits the $K=1$ baseline within $80$~GB, and additionally $\mu=16$ for $K\in\{4,8\}$, where context sharing saves enough activation memory.
Step time is averaged over steps $100$--$2500$ to capture steady-state throughput, excluding FSDP initialization and external logger startup overhead.

\paragraph{Training Speedup.}
As reported in Table~\ref{tab:e2e_speedup}, at fixed $\mu=8$, increasing $K$ simultaneously reduces step time and memory, yielding speedups from $1.30\times$ at $K=2$ to $1.72\times$ at $K=8$, consistent with the theoretical limit $2/(1+1/K)$.
The saved memory can optionally be reinvested in a larger micro-batch: $\mu=16$ reaches up to $1.75\times$ speedup.
Appendix~\ref{app:memory_scaling} provides the complete memory and feasibility analysis.

\begin{table}[H]
    \centering
    \resizebox{0.92\columnwidth}{!}{
    \begin{tabular}{cc|ccc}
    \toprule
    $\boldsymbol{K}$ & $\boldsymbol{\mu}$ & \textbf{Step time (s)} & \textbf{Speedup} & \textbf{Mem (GiB)} \\
    \midrule
    1 &  8 & 5.23 & 1.00$\times$ & 66.0 \\
    2 &  8 & 4.02 & 1.30$\times$ & 53.7 \\
    4 &  8 & 3.40 & 1.54$\times$ & 46.4 \\
    8 &  8 & 3.04 & 1.72$\times$ & 43.3 \\
    \midrule
    4 & 16 & 3.26 & 1.60$\times$ & 79.2 \\
    8 & 16 & 2.99 & 1.75$\times$ & 73.4 \\
    \bottomrule
    \end{tabular}
    }
    \caption{Training efficiency of \name{} at the 1028M scale. The micro-batch size $\mu$ is measured in masked copies. Full results at longer contexts are in Appendix~\ref{app:memory_scaling}.}
    \label{tab:e2e_speedup}
\end{table}

\begin{figure}[t]
\centering
\includegraphics[width=0.9\linewidth]{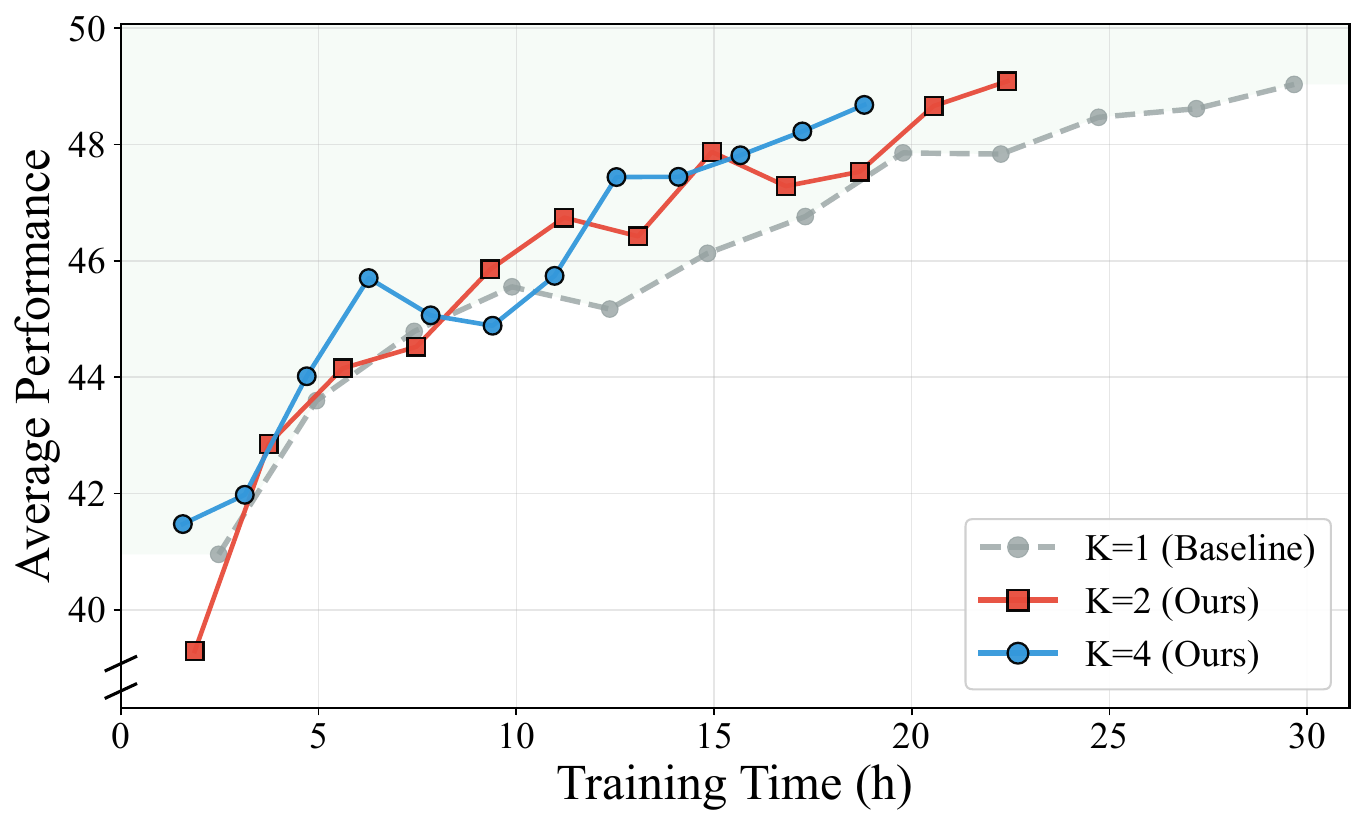}
\caption{Training efficiency: Time vs. Performance. Our method establishes a superior Pareto frontier by achieving comparable performance with less training time.}
\label{fig:sft_pareto}
\end{figure}

\subsection{AR-to-Diffusion Adaptation}

We further validate \name{} in the AR-to-Diffusion setting, where a pretrained autoregressive model is adapted into a block diffusion language model.

\paragraph{Models.}

We initialize our model from Qwen2.5-1.5B-Instruct~\citep{qwen25} and fine-tune it into a block diffusion language model following the training recipe of Fast-dLLM v2~\citep{fastdllmv2}.
The fine-tuning data is sampled from the LLaMA-Nemotron post-training dataset~\citep{nemotronpost} and the IFEval dataset~\citep{ifeval}.
All models are trained for $6000$ optimizer steps.
Detailed data mixture, token budgets, and optimization hyperparameters are provided in Appendix~\ref{app:sft_details}.

\paragraph{Benchmarks.}

We evaluate general ability on MMLU~\citep{mmlu} and GPQA~\citep{gpqa}, mathematical reasoning on GSM8K~\citep{gsm8k} and MATH~\citep{math}, and code generation on MBPP~\citep{mbpp} and HumanEval~\citep{humaneval}.
All benchmarks are evaluated in the zero-shot setting, except MMLU which uses the 5-shot setting.

\paragraph{Results.}
Table~\ref{tab:ar2diff_main_results} reports the AR-to-Diffusion results.
$K{=}2$ achieves comparable downstream quality to the $K{=}1$ baseline while using only about $75.6\%$ of its wall-clock training time.
Pushing further to $K{=}4$ reduces the training time to roughly $63.4\%$ of the baseline, with a modest decrease in the average score.
As visualized in Figure~\ref{fig:sft_pareto}, \name{} thus establishes a strictly better performance--efficiency Pareto frontier.

\section{Conclusion}

We presented \name{}, a simple training paradigm for Block Diffusion Language Models that mitigates their low computational utilization.
Specifically, \name{} processes $K$ masked views of the same sequence in a single forward pass through context-sharing sparse attention, lifting utilization from $50\%$ to $K/(1+K)$.
Across both pretraining and AR-to-Diffusion adaptation, \name{} consistently improves training efficiency for Block Diffusion Language Models.
In pretraining, under matched compute, the efficiency gain from context-shared multi-mask training decisively outweighs the cost of reduced unique-data exposure.
Our AR-to-Diffusion adaptation experiments instead compare models under matched optimizer steps and report the corresponding wall-clock training time.
Together, these findings establish mask diversity as a more compute-efficient axis for scaling Block Diffusion Language Models.

\bibliography{custom}

\appendix

\section{Training Objectives and Theoretical Analysis}

\subsection{Unbiasedness of the Idealized MMT Estimator}
\label{app:unbiased}

We prove that the \emph{idealized} \name{} objective of Eq.~(\ref{eq:mmt_loss}), in which the $K$ mask patterns are sampled independently and every noised view is scored with the original importance-weighted objective, is an unbiased estimator of the BDLM objective. Recall that the BDLM loss for a single sample $\mathbf{x}$ is:
\begin{equation}
\begin{aligned}
    &\mathcal{L}_{\mathrm{BDLM}}(\mathbf{x}) \\
    &\quad = -\mathbb{E}_{\boldsymbol{t}, \mathbf{x}^{\boldsymbol{t}}}
    \left[
    \sum_{i=1}^N
    \frac{\mathbb{I}\!\left[x_i^{\boldsymbol{t}} = \mathtt{M}\right]}{t_j}
    \ell_{\theta,i}^{\mathrm{BDLM}}(t_j)
    \right], \\
    &\ell_{\theta,i}^{\mathrm{BDLM}}(t_j)
    = \log p_{\theta}\left(
    x_i \,\middle|\, \mathbf{b}_{<j}, \mathbf{b}_{j}^{t_j}
    \right).
\end{aligned}
\end{equation}
where $j = \lceil i/B \rceil$ is the block index for token $i$, and the expectation is over the block-wise noise levels $\boldsymbol{t} = (t_1, \dots, t_{N_b})$ with $t_j \sim \mathcal{U}(0,1)$ and the stochastic masking process.

\begin{theorem}[Unbiasedness of the idealized estimator]
\label{thm:unbiased}
Assume that
(i) the $K$ block-wise noise levels $\{\boldsymbol{t}_k\}_{k=1}^K$ are i.i.d. samples from $\mathcal{U}(0,1)^{N_b}$ and the corresponding corrupted sequences $\{\mathbf{x}^{\boldsymbol{t}_k}\}_{k=1}^K$ are obtained by independent Bernoulli masking; and
(ii) every noised view is scored with the importance-weighted objective of Eq.~(\ref{eq:bdlm_loss}), i.e., each masked token is weighted by the inverse of the noise level of its own block.
Then:
\begin{equation}
\begin{aligned}
    - \mathbb{E}_{\{\boldsymbol{t}_k\}, \{\mathbf{x}^{\boldsymbol{t}_k}\}} \Bigg[ \frac{1}{K} \sum_{k=1}^K \sum_{i=1}^N &\frac{\mathbb{I}\!\left[x_i^{\boldsymbol{t}_k} = \mathtt{M}\right]}{t_k^j} \ell_{\theta,i}^{\mathrm{BDLM}}(t_k^j) \Bigg] \\
    &= \mathcal{L}_{\mathrm{BDLM}}(\mathbf{x}).
\end{aligned}
\end{equation}
\end{theorem}

\begin{proof}
Define the loss per noised view:
\begin{equation}
    \ell_k(\mathbf{x}) \triangleq -\sum_{i=1}^N \frac{\mathbb{I}\!\left[x_i^{\boldsymbol{t}_k} = \mathtt{M}\right]}{t_k^j} \ell_{\theta,i}^{\mathrm{BDLM}}(t_k^j).
\end{equation}
By linearity of expectation:
\begin{equation}
    \mathbb{E}\left[ \frac{1}{K} \sum_{k=1}^K \ell_k(\mathbf{x}) \right] = \frac{1}{K} \sum_{k=1}^K \mathbb{E}[\ell_k(\mathbf{x})].
\end{equation}
Since each $(\boldsymbol{t}_k, \mathbf{x}^{\boldsymbol{t}_k})$ is sampled from the same distribution as $(\boldsymbol{t}, \mathbf{x}^{\boldsymbol{t}})$ in BDLM:
\begin{equation}
\begin{aligned}
    \mathbb{E}[\ell_k(\mathbf{x})] &= \mathbb{E}_{\boldsymbol{t}, \mathbf{x}^{\boldsymbol{t}}}[\ell(\mathbf{x})] \\
    &= \mathcal{L}_{\mathrm{BDLM}}(\mathbf{x}), \quad \forall k \in \{1, \ldots, K\}.
\end{aligned}
\end{equation}
Therefore:
\begin{equation}
\begin{aligned}
    \mathbb{E}\left[ \frac{1}{K} \sum_{k=1}^K \ell_k(\mathbf{x}) \right] &= \frac{1}{K} \cdot K \cdot \mathcal{L}_{\mathrm{BDLM}}(\mathbf{x}) \\
    &= \mathcal{L}_{\mathrm{BDLM}}(\mathbf{x}).
\end{aligned}
\end{equation}
\end{proof}

\begin{remark}[Variance and compute]
Under the assumptions of Theorem~\ref{thm:unbiased}, \name{} introduces no bias—it simply uses $K$ Monte Carlo samples to estimate the same expected loss as BDLM, with each mask pattern sampled independently while sharing the same clean context $\mathbf{x}$. Crucially, while a naive $K$-sample Monte Carlo estimate would require $K$ independent BDLM forward passes (with a total cost of $2K$ context-length sequences), \name{} obtains the same estimate in a single forward pass over only $1{+}K$ sequences via context sharing (see Sec.~\ref{sec:complexity}), thereby reducing mask-sampling variance at \emph{substantially lower} compute than naive $K$-sample BDLM.
\end{remark}

\begin{remark}[Scope of the unbiasedness result]
\label{rmk:scope}
Theorem~\ref{thm:unbiased} applies to the idealized objective of Eq.~(\ref{eq:mmt_loss}). The main experiments instead use complementary masking (Appendix~\ref{app:complementary_masking}) and equal-weight cross-entropy (Appendix~\ref{app:detailed_ablation}), which do not satisfy assumptions (i) and (ii). This practical recipe is biased relative to the BDLM objective; we adopt it for lower gradient variance and better empirical NELBO.
\end{remark}

\subsection{Complementary Masking Formulation}
\label{app:complementary_masking}

As introduced in Section~\ref{sec:method_ours}, we adopt the complementary masking strategy~\citep{fastdllmv2} within our context-sharing paradigm.
Instead of independently sampling $K$ mask patterns, we sample $K/2$ pairs of complementary mask patterns.
The training objective of \name{} becomes:
\begin{equation}
    \mathcal{L}_{\text{\name{}}} = -\mathbb{E}_{\{\boldsymbol{t}_v\}_{v=1}^{K/2}, \mathbf{x}, \{\mathbf{x}^{\boldsymbol{t}_v}\}_{v=1}^{K/2}} \Bigg[
    \frac{1}{K} \sum_{v=1}^{K/2} \mathcal{L}_{\text{pair}}^{(v)}\Bigg].
\end{equation}
Each pair of complementary masks consists of an original mask pattern $m$ and its inverse $\bar m = 1-m$, generating two noisy sequences $\mathbf{x}^{\boldsymbol{t}_v}$ and $\bar{\mathbf{x}}^{\boldsymbol{t}_v}$, where
\begin{equation}
    \bar{x}_i^{\boldsymbol{t}_v} =
    \begin{cases}
        x_i & \text{if } x_i^{\boldsymbol{t}_v} = \mathtt{M}, \\
        \mathtt{M} & \text{otherwise}.
    \end{cases}
\end{equation}
The paired loss is then defined as
\begin{equation}
\begin{aligned}
    \mathcal{L}_{\text{pair}}^{(v)} = & \sum_{i=1}^N [x_i^{\boldsymbol{t}_v} = \mathtt{M}] \log p_{\theta}(x_i \mid \mathbf{b}_{<j}, \mathbf{b}_{j}^{\boldsymbol{t}_v}) \\
    + & \sum_{i=1}^N [\bar{x}_i^{\boldsymbol{t}_v} = \mathtt{M}] \log p_{\theta}(x_i \mid \mathbf{b}_{<j}, \bar{\mathbf{b}}_{j}^{\boldsymbol{t}_v}),
\end{aligned}
\end{equation}
where $\bar{\mathbf{b}}^{\boldsymbol{t}_v}_{j}$ is the $j$-th noisy block of $\bar{\mathbf{x}}^{\boldsymbol{t}_v}$ (with $j=\lceil i/B \rceil$). We eliminate the normalization factor $1/t_v^j$ following \citet{fastdllmv2}, as the complementary masks jointly cover all $N$ tokens.

\subsection{Detailed Training Objective Ablation}
\label{app:detailed_ablation}

Table~\ref{tab:objective_ablation_full} provides the full training objective ablation at the 336M scale with $B{=}64$ and $K{=}1$.
In addition to the comparison between our default Equal-weight CE objective and the Original Block Diffusion NELBO in Table~\ref{tab:masking_ablation_main}, we evaluate two related variants. We organize all four objectives below as successive modifications of the \textbf{Original Block Diffusion NELBO}, the SMDM-style per-token NELBO estimator~\citep{smdm} that importance-weights each masked token by $1/p_{\text{mask}}$.

\paragraph{Stabilized NELBO.} This objective formalizes a variance-reduction modification on top of the Original Block Diffusion NELBO. Let $M_i := \mathbb{I}[x_i^{\boldsymbol{t}}=\mathtt{M}]$ denote the token-level mask indicator, and let
\begin{equation}
m_j \;:=\; \sum_{i \in \text{block}_j} M_i,
\end{equation}
denote the empirical number of masked tokens in block $j$, with $\mathbb{E}_{M\mid t_j}[m_j] = B \cdot t_j$ under i.i.d. Bernoulli masking. We further abbreviate the BDLM log-likelihood in Eq.~(\ref{eq:bdlm_loss}) as $\ell_i := \ell_{\theta,i}^{\mathrm{BDLM}}(t_j)$ for token $i$ in block $j$. In our implementation, the Original Block Diffusion NELBO is normalized by the total noisy-token count $N$ per sample, following the per-token form used in SMDM~\citep{smdm}. Using $N = N_b \cdot B$, this objective admits a block-wise regrouping:
\begin{equation}
\begin{aligned}
\mathcal{L}_{\mathrm{ori}}
&= -\,\mathbb{E}\!\left[\frac{1}{N}\sum_{i=1}^{N}\frac{M_i\,\ell_i}{t_j}\right] \\
&= -\,\mathbb{E}\!\left[\frac{1}{N_b}\sum_{j=1}^{N_b}\frac{1}{B\,t_j}\sum_{i \in \text{block}_j}\!\! M_i\,\ell_i\right],
\end{aligned}
\label{eq:ori_blockwise}
\end{equation}
i.e., the block-internal weight $1/(B\,t_j)$ is the inverse \emph{expected} mask count $1/\mathbb{E}[m_j \mid t_j]$. Stabilized NELBO substitutes this expected count $B\,t_j$ with the empirically sampled count $m_j$:
\begin{equation}
\mathcal{L}_{\mathrm{stab}}
= -\,\mathbb{E}\!\left[\frac{1}{N_b}\sum_{j=1}^{N_b}\frac{\mathbb{I}[m_j>0]}{m_j}\!\!\sum_{i \in \text{block}_j}\!\! M_i\,\ell_i\right],
\label{eq:stab_blockwise}
\end{equation}
with the convention that blocks containing no masked tokens ($m_j = 0$) contribute zero. Since $\mathbb{E}_{M\mid t_j}[m_j] = B\,t_j$, the substitution preserves the first moment. It also keeps the variance bounded because $1/m_j \le 1$ whenever $m_j \ge 1$, whereas $1/(B\,t_j)$ diverges as $t_j \to 0$. Under i.i.d. Bernoulli masking, however, this estimator is biased in the small-$t$ regime, since blocks with $m_j = 0$ contribute zero yet still occupy a slot in the constant block-count denominator $N_b$, leading to a small-$t$ underestimation of the true NELBO.

\paragraph{Shared-$t$ CE.} This variant starts from Stabilized NELBO and changes how $t$ is sampled: instead of drawing an independent $t_j$ for each block, we follow SDAR~\citep{sdar} and share a single noise level $t$ across all blocks within a sequence. Under this per-sample $t$, all blocks in a sequence share the same $p_{\text{mask}}$, so the block-level heterogeneity that the $1/m_j$ normalization in Eq.~(\ref{eq:stab_blockwise}) was designed to absorb disappears, and the per-block normalization naturally collapses to a sequence-level one. The loss objective consequently reduces to an equal-weight cross-entropy over masked tokens, normalized by the total masked-token count $\sum_{j=1}^{N_b} m_j$ in each sequence.

\paragraph{Equal-weight CE.} This variant restores the per-block $t_j$ schedule of Stabilized NELBO while keeping the sequence-level CE form that Shared-$t$ CE arrived at: each masked token contributes equally to the cross-entropy, and the loss is normalized by the sample-level mask count $\sum_{j=1}^{N_b} m_j$ rather than the block-level $m_j$. This is the same objective as Fast-dLLM v2~\citep{fastdllmv2} and serves as our default in the main experiments.

As shown in Table~\ref{tab:objective_ablation_full}, both Stabilized NELBO and Equal-weight CE substantially improve over Original Block Diffusion NELBO, confirming that replacing the high-variance $1/p_{\text{mask}}$ weight with empirical mask counts is beneficial. Comparing Equal-weight CE against Shared-$t$ CE, which differ only in whether $t$ is sampled per block or per sample, the per-block schedule yields a clear additional improvement, suggesting that the diversity of block-level noise levels provides useful training signal. Equal-weight CE combines both improvements and attains the best NELBO on both the in-domain validation set and the OOD average.

\begin{table*}[h]
    \centering
    \resizebox{\textwidth}{!}{
    \begin{tabular}{l c *{7}{c} c}
    \toprule
    \multirow{2}{*}{\textbf{Method}} & \textbf{ID (Val)} & \multicolumn{7}{c}{\textbf{Out-of-Domain (OOD)}} & \multirow{2}{*}{\textbf{Mean OOD}} \\
    \cmidrule(lr){2-2}\cmidrule(lr){3-9}
    & SlimPajama & PTB & WikiText & LM1B & AG News & PubMed & LAMBADA & ArXiv & \\
    \midrule
    Original Block Diffusion NELBO & 3.032 {\color{gray}\scriptsize (baseline)} & 4.549 & 3.326 & 3.906 & 3.857 & 2.892 & 3.758 & 2.917 & 3.601 {\color{gray}\scriptsize (baseline)} \\
    Stabilized NELBO & 2.996 {\color{teal}\scriptsize ($\downarrow$0.036)} & 4.487 & 3.301 & 3.868 & 3.810 & 2.856 & 3.736 & 2.883 & 3.563 {\color{teal}\scriptsize ($\downarrow$0.038)} \\
    Shared-$t$ CE & 3.034 {\color{purple}\scriptsize ($\uparrow$0.002)} & 4.560 & 3.337 & 3.903 & 3.848 & 2.899 & 3.748 & 2.916 & 3.602 {\color{purple}\scriptsize ($\uparrow$0.001)} \\
    Equal-weight CE & \textbf{2.964} {\color{teal}\scriptsize ($\downarrow$0.068)} & \textbf{4.465} & \textbf{3.264} & \textbf{3.857} & \textbf{3.774} & \textbf{2.809} & \textbf{3.723} & \textbf{2.837} & \textbf{3.533} {\color{teal}\scriptsize ($\downarrow$0.068)} \\
    \bottomrule
    \end{tabular}
    }
    \caption{Full training objective ablation at the 336M scale ($B{=}64$, $K{=}1$). We report NELBO on the in-domain validation set (SlimPajama), per-dataset NELBO on 7 OOD datasets, and the average across them.}
    \label{tab:objective_ablation_full}
\end{table*}

\section{Pretraining Details and Additional Results}

\subsection{Experimental Details}
\label{app:pretraining_details}

\paragraph{Model configurations.}
All models adopt the LLaMA-style Transformer architecture of SMDM~\citep{smdm}, with rotary position embeddings, RMSNorm, SwiGLU feed-forward layers, and a $32{,}000$-entry vocabulary.
Following \citet{smdm}, model scales are named by non-embedding parameter count (Table~\ref{tab:model_configs}).

\begin{table}[t]
\centering
\resizebox{\columnwidth}{!}{
\begin{tabular}{lccccrr}
\toprule
\textbf{Scale} & \textbf{$L$} & \textbf{$d$} & \textbf{$d_{\text{ff}}$} & \textbf{Heads} & \textbf{Non-emb.} & \textbf{Total} \\
\midrule
75M    & 16 & 640  & 1600 & 10 & 75.4M   & 116.3M  \\
113M   & 12 & 768  & 3072 & 12 & 113.3M  & 162.4M  \\
170M   & 18 & 768  & 3072 & 12 & 169.9M  & 219.1M  \\
336M   & 20 & 1024 & 4096 & 16 & 335.6M  & 401.1M  \\
1028M  & 20 & 1792 & 7168 & 14 & 1027.7M & 1142.4M \\
\bottomrule
\end{tabular}
}
\caption{Architectural hyperparameters of the five pretraining scales. $L$ is the number of Transformer layers, $d$ the hidden dimension, and $d_{\text{ff}}$ the feed-forward dimension.}
\label{tab:model_configs}
\end{table}

\paragraph{Optimization.}
For all pretraining runs, we use the AdamW optimizer~\citep{adamw} with a peak learning rate of $2e-4$.
The learning rate is warmed up for the first $1\%$ of the total training steps and then decayed with a cosine schedule.

\paragraph{Evaluation Corpora.}
For in-domain evaluation, we report NELBO on the held-out validation split of SlimPajama~\citep{slimpajama}.
For out-of-domain evaluation, following BD3-LMs~\citep{bd3lms}, we evaluate zero-shot likelihood generalization on Penn Treebank (PTB)~\citep{ood-ptb}, WikiText-103~\citep{ood-wikitext}, the One Billion Word Benchmark (LM1B)~\citep{ood-lm1b}, LAMBADA~\citep{ood-lambada}, AG News~\citep{ood-agnews}, and the PubMed and ArXiv subsets of the Scientific Papers corpus~\citep{ood-pubmed-arxiv}.

\subsection{Additional Pretraining Curves}
\label{app:pretrain_validation_nelbo_bk16}

\begin{figure*}[t]
\centering
\includegraphics[width=0.49\textwidth]{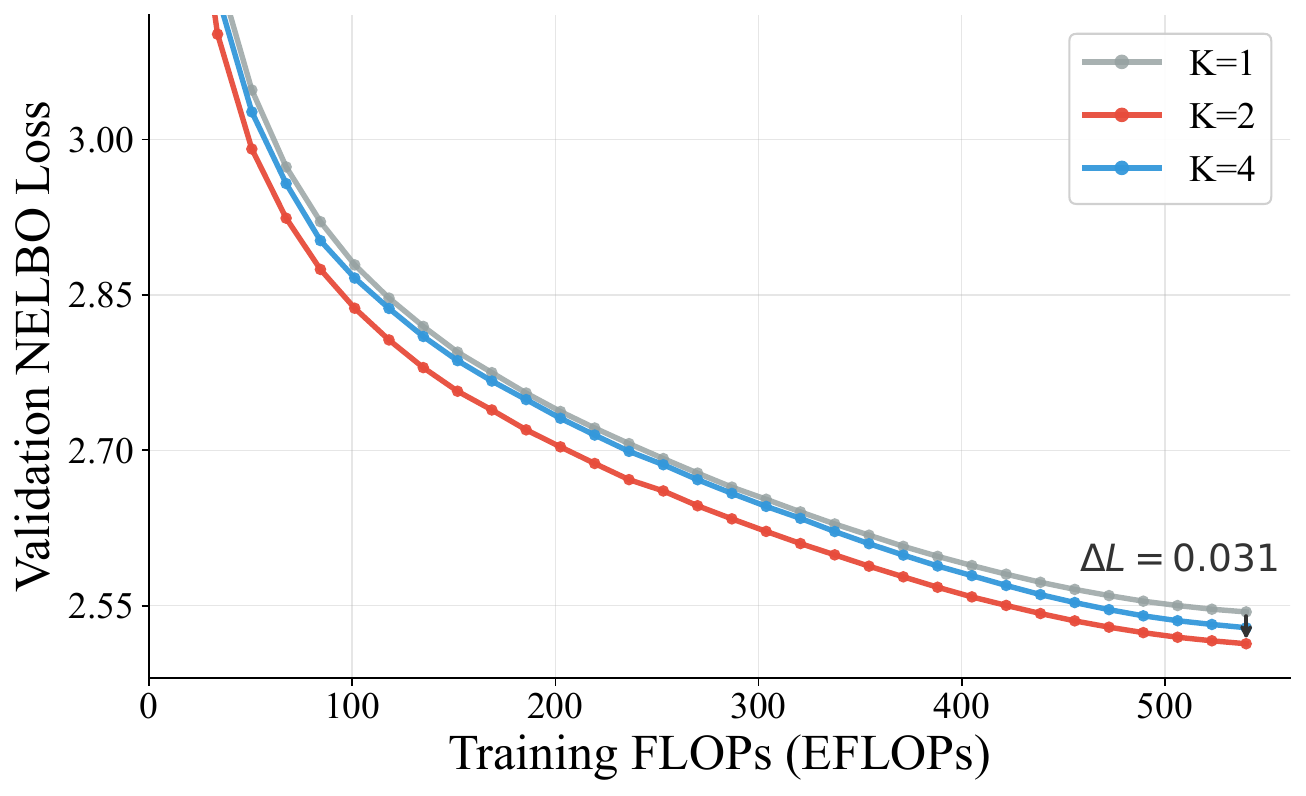}
\hfill
\includegraphics[width=0.49\textwidth]{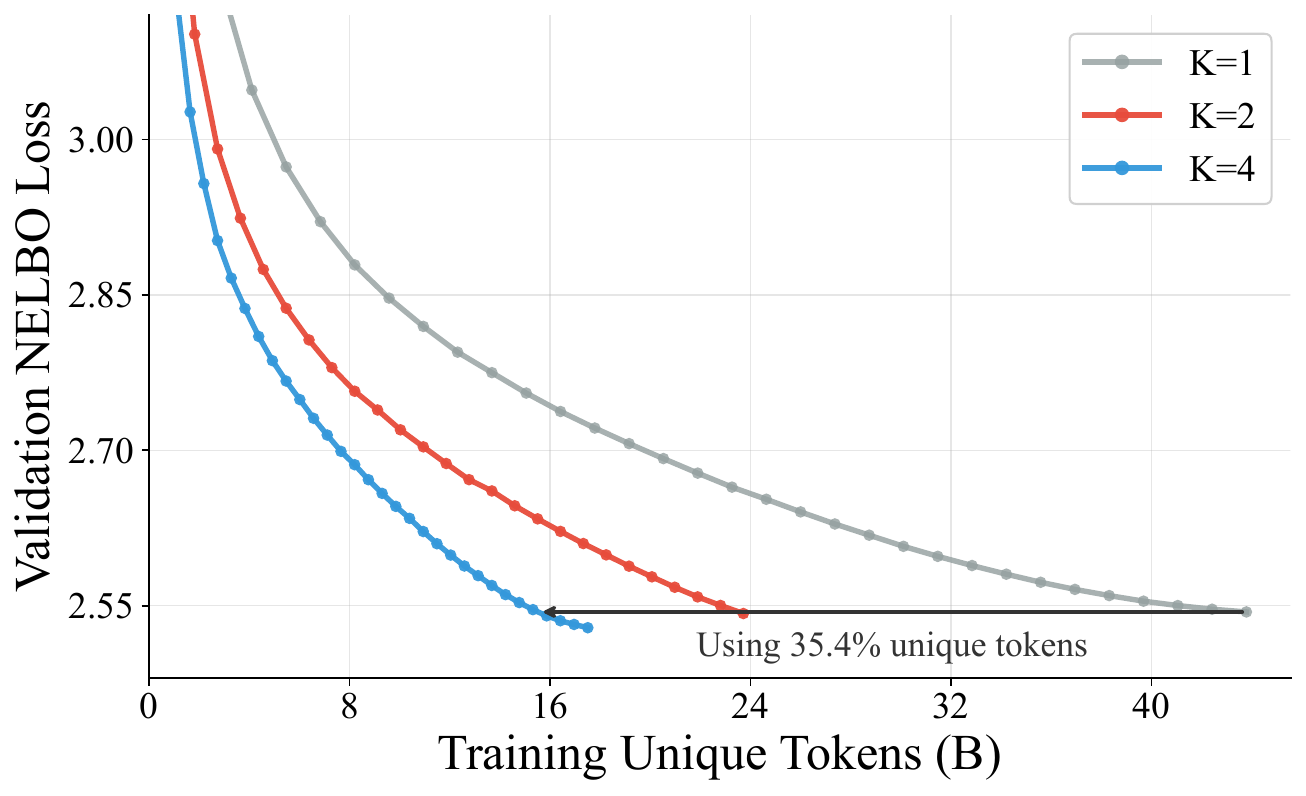}
\caption{NELBO on SlimPajama validation set throughout pretraining of the 1028M model with block size $B=16$, measured by training FLOPs (left) and consumed unique tokens (right). \name{} reaches lower NELBO under both metrics with multiple mask patterns, demonstrating improved compute and token efficiency from context sharing.}
\label{fig:pretrain_validation_nelbo_bk16}
\end{figure*}

Here, we present the pretraining curves of the 1028M model for block size $B=16$. Figure~\ref{fig:pretrain_validation_nelbo_bk16} plots the Negative Evidence Lower Bound (NELBO) on the SlimPajama validation set against both training FLOPs and the number of consumed unique tokens. Consistent with the observations at $B=64$, \name{} with multiple mask patterns ($K>1$) consistently achieves a lower NELBO than the single-mask baseline ($K=1$) under both matched-compute and matched-data comparisons.

\subsection{Parameter Scaling Raw Results}
\label{app:parameter_scaling_raw}

Table~\ref{tab:parameter_scaling_raw} reports the SlimPajama validation losses used in the parameter scaling study shown in Figure~\ref{fig:parameter_scaling}. We allocate training FLOPs across model sizes following Chinchilla~\citep{chinchilla} ($C \propto N^2$).

\begin{table}[t]
\centering
\resizebox{\columnwidth}{!}{
\begin{tabular}{lcccc}
\toprule
\textbf{Model Size} & \textbf{FLOPs ($10^{18}$)} & \textbf{$K=1$} & \textbf{$K=2$} & \textbf{$K=4$} \\
\midrule
75M   & 3.03 & 3.593 & 3.530 & 3.535 \\
113M  & 6.84 & 3.413 & 3.355 & 3.366 \\
170M  & 15   & 3.253 & 3.204 & 3.207 \\
336M  & 60   & 2.964 & 2.921 & 2.928 \\
1028M & 540  & 2.605 & 2.569 & 2.574 \\
\bottomrule
\end{tabular}
}
\caption{Training FLOPs budgets and raw SlimPajama validation losses across five model scales for $K \in \{1, 2, 4\}$ at block size $B=64$.}
\label{tab:parameter_scaling_raw}
\end{table}

\subsection{Detailed Complementary Masking Results}
\label{app:complementary_masking_detailed}

Table~\ref{tab:complementary_masking_full} reports the per-dataset NELBO underlying the complementary masking ablation summarized in Table~\ref{tab:complementary_masking_ablation}. For both $K=2$ and $K=4$, complementary masking (w/ CM) improves over independently sampled masks (w/o CM) on the SlimPajama validation set and on the mean OOD NELBO, and the gain is consistent across the majority of OOD corpora.

\begin{table*}[h]
    \centering
    \resizebox{\textwidth}{!}{
    \begin{tabular}{l c *{7}{c} c}
    \toprule
    \multirow{2}{*}{\textbf{Method}} & \textbf{ID (Val)} & \multicolumn{7}{c}{\textbf{Out-of-Domain (OOD)}} & \multirow{2}{*}{\textbf{Mean OOD}} \\
    \cmidrule(lr){2-2}\cmidrule(lr){3-9}
    & SlimPajama & PTB & WikiText & LM1B & AG News & PubMed & LAMBADA & ArXiv & \\
    \midrule
    $K=2$, w/o CM & 2.935 & 4.456 & 3.246 & 3.836 & 3.725 & 2.775 & 3.716 & 2.814 & 3.510 \\
    $K=2$, w/  CM & \textbf{2.921} & 4.515 & 3.232 & 3.837 & 3.713 & 2.759 & 3.698 & 2.799 & \textbf{3.508} \\
    \midrule
    $K=4$, w/o CM & 2.937 & 4.470 & 3.239 & 3.831 & 3.735 & 2.778 & 3.691 & 2.816 & 3.509 \\
    $K=4$, w/  CM & \textbf{2.928} & 4.450 & 3.235 & 3.811 & 3.715 & 2.763 & 3.698 & 2.813 & \textbf{3.498} \\
    \bottomrule
    \end{tabular}
    }
    \caption{Full complementary masking (CM) ablation at the 336M scale with block size $B=64$. We report NELBO on the in-domain validation set (SlimPajama), per-dataset NELBO on 7 OOD datasets, and the average across them.}
    \label{tab:complementary_masking_full}
\end{table*}

\section{Efficiency and Practical Selection of \texorpdfstring{$K$}{K}}

\subsection{Trade-off and Practical Selection of \texorpdfstring{$K$}{K}}
\label{app:k_selection}

Increasing $K$ amortizes the shared clean-context computation over more corrupted views, but under a fixed compute budget it also reduces the number of unique clean sequences seen during training.
Let $C_0$ be the cost of processing one sequence copy.
An \name{} bundle costs $(K+1)C_0$ and provides $K$ denoising views.
Relative to the $K=1$ baseline, the denoising-view throughput and unique-data exposure under the same theoretical FLOPs budget are
\begin{equation}
R_{\mathrm{view}}(K)=\frac{2K}{K+1},
\qquad
R_{\mathrm{unique}}(K)=\frac{2}{K+1}.
\label{eq:k_tradeoff}
\end{equation}
These quantities evolve differently as $K$ increases.
Moving from $K=1$ to $K=2$ raises denoising-view throughput to $1.333\times$, while retaining $66.7\%$ of the baseline unique-token exposure.
In contrast, moving from $K=4$ to $K=8$ raises view throughput only from $1.600\times$ to $1.778\times$, while reducing unique-token exposure from $40.0\%$ to $22.2\%$.

\begin{table*}[t]
    \centering
    \resizebox{\textwidth}{!}{
    \begin{tabular}{c cc c *{7}{c} c}
    \toprule
    \multirow{2}{*}{$\boldsymbol{K}$} &
    \multirow{2}{*}{$\boldsymbol{R_{\mathrm{view}}}$} &
    \multirow{2}{*}{$\boldsymbol{R_{\mathrm{unique}}}$} &
    \textbf{ID (Val)} & \multicolumn{7}{c}{\textbf{Out-of-Domain (OOD)}} &
    \multirow{2}{*}{\textbf{Mean OOD}} \\
    \cmidrule(lr){4-4}\cmidrule(lr){5-11}
    & & & SlimPajama & PTB & WikiText & LM1B & AG News & PubMed & LAMBADA & ArXiv & \\
    \midrule
    1 & 1.000$\times$ & 1.000$\times$ & 2.964 & 4.465 & 3.264 & 3.857 & 3.774 & 2.809 & 3.723 & 2.837 & 3.533 \\
    2 & 1.333$\times$ & 0.667$\times$ & \textbf{2.921} & 4.515 & \textbf{3.232} & 3.837 & \textbf{3.713} & \textbf{2.759} & \textbf{3.698} & \textbf{2.799} & 3.508 \\
    4 & 1.600$\times$ & 0.400$\times$ & 2.928 & \textbf{4.450} & 3.235 & \textbf{3.811} & 3.715 & 2.763 & \textbf{3.698} & 2.813 & \textbf{3.498} \\
    6 & 1.714$\times$ & 0.286$\times$ & 2.941 & 4.470 & 3.247 & 3.842 & 3.739 & 2.785 & 3.707 & 2.828 & 3.517 \\
    8 & 1.778$\times$ & 0.222$\times$ & 2.965 & 4.517 & 3.264 & 3.853 & 3.762 & 2.806 & 3.711 & 2.847 & 3.537 \\
    \bottomrule
    \end{tabular}
    }
    \caption{Quality--efficiency trade-off across $K$ at the 336M scale with $B=64$ under matched compute. $R_{\mathrm{view}}$ and $R_{\mathrm{unique}}$ are defined relative to $K=1$.}
    \label{tab:large_k_ablation}
\end{table*}

The measured wall-clock results exhibit the same diminishing-return pattern.
At fixed $\mu=8$, the measured speedups $S(K)$ over $K=1$ are $1.30\times$, $1.54\times$, and $1.72\times$ for $K=2$, $4$, and $8$, respectively (Table~\ref{tab:memory_speed_full}).
Because each step sees only $1/K$ as many unique sequences, the corresponding relative unique-token throughput under a fixed wall-clock budget is $S(K)/K$, namely $0.650\times$, $0.385\times$, and $0.215\times$.
Thus, larger $K$ continues to improve systems throughput, but each increment brings a smaller speed gain while sacrificing a substantial fraction of unique training data.

Table~\ref{tab:large_k_ablation} confirms the consequence for model quality.
$K=2$ achieves the best in-domain NELBO and $K=4$ the best mean OOD NELBO, while increasing $K$ to $6$ or $8$ weakens the benefit of \name{}.
These results support $K=2$ as a default, with $K=4$ preferable when OOD NELBO is the primary target.

\subsection{Detailed Memory Scalability}
\label{app:memory_scaling}

We measure the micro-batch size $\mu$ in \emph{masked copies}.
At fixed $\mu$, the $K=1$ baseline processes approximately $2\mu N$ token representations per micro-batch, whereas \name{} shares each clean sequence among $K$ corrupted copies and processes approximately $\mu(1+1/K)N$.
Consequently, increasing $K$ reduces activation memory at the same $\mu$; the saved memory can instead be used to increase $\mu$ and reduce gradient-accumulation overhead.

\begin{table}[t]
    \centering
    \resizebox{\columnwidth}{!}{
    \begin{tabular}{c ccc ccc}
    \toprule
    & \multicolumn{3}{c}{$\boldsymbol{\mu=8}$} & \multicolumn{3}{c}{$\boldsymbol{\mu=16}$} \\
    \cmidrule(lr){2-4}\cmidrule(lr){5-7}
    $\boldsymbol{K}$ & \textbf{Step (s)} & \textbf{Speedup} & \textbf{Mem.} &
    \textbf{Step (s)} & \textbf{Speedup} & \textbf{Mem.} \\
    \midrule
    1 & 5.23 & 1.00$\times$ & 66.0 & OOM & -- & OOM \\
    2 & 4.02 & 1.30$\times$ & 53.7 & OOM & -- & OOM \\
    4 & 3.40 & 1.54$\times$ & 46.4 & 3.26 & 1.60$\times$ & 79.2 \\
    8 & 3.04 & 1.72$\times$ & 43.3 & 2.99 & 1.75$\times$ & 73.4 \\
    \bottomrule
    \end{tabular}
    }
    \caption{Complete speed and memory results for the 1028M model at context length 2k on A800-80GB GPUs. Memory is reported in GiB.}
    \label{tab:memory_speed_full}
\end{table}

Table~\ref{tab:memory_speed_full} separates the effect of $K$ from that of $\mu$.
At the controlled $\mu=8$, memory decreases monotonically from 66.0~GiB at $K=1$ to 43.3~GiB at $K=8$.
Doubling to $\mu=16$ is infeasible for $K\in\{1,2\}$ on the same hardware but becomes feasible once sufficient memory is saved at $K\in\{4,8\}$.

\begin{table}[t]
    \centering
    \resizebox{0.75\columnwidth}{!}{
    \begin{tabular}{cc cc}
    \toprule
    \textbf{Context} & $\boldsymbol{K}$ &
    \textbf{Mem. ($\boldsymbol{\mu=4}$)} &
    \textbf{Mem. ($\boldsymbol{\mu=8}$)} \\
    \midrule
    \multirow{3}{*}{4k} & 1 & 64.5 & OOM \\
                         & 2 & 52.4 & OOM \\
                         & 4 & 46.1 & 79.0 \\
    \midrule
    \multirow{3}{*}{8k} & 1 & 118.3 & OOM \\
                         & 2 & 91.8  & 168.2 \\
                         & 4 & 81.5  & 145.7 \\
    \bottomrule
    \end{tabular}
    }
    \caption{Memory usage (GiB) at longer context lengths. 4k is measured on A800-80GB GPUs and 8k on B200-180GB GPUs.}
    \label{tab:long_context_memory}
\end{table}

The same pattern persists at longer contexts (Table~\ref{tab:long_context_memory}).
At 4k, doubling $\mu$ from 4 to 8 exceeds the A800 memory limit for $K\in\{1,2\}$ but fits at $K=4$.
At 8k on B200 GPUs, $\mu=8$ is infeasible for $K=1$ but fits for $K\in\{2,4\}$.
Across all tested context lengths, increasing $K$ consistently lowers memory at fixed $\mu$ and can make larger micro-batches feasible.

\section{AR-to-Diffusion Details and Results}

\subsection{Training Setup and Data Mixture}
\label{app:sft_details}

\paragraph{Training setup.}
For AR-to-Diffusion adaptation, we use block size $B=32$, context length $2048$, and a global batch size of $512$ masked copies.
All runs are trained for $6000$ optimizer steps with AdamW~\citep{adamw}.
The learning rate is warmed up for the first $500$ steps and then decayed with a cosine schedule, with a peak learning rate of $4e-5$.
Under this fixed masked-copy budget, the $K{=}1$ run consumes approximately $6.29$B unique tokens, while $K{=}2$ and $K{=}4$ consume approximately $3.15$B and $1.57$B unique tokens, respectively.

\paragraph{Data mixture.}
We sample fine-tuning examples from the SFT portion of the LLaMA-Nemotron post-training dataset~\citep{nemotronpost}.
Table~\ref{tab:sft_data_mixture} reports the normalized sampling mixture used in our AR-to-Diffusion runs.

\begin{table}[t]
\centering
\resizebox{0.5\linewidth}{!}{
\begin{tabular}{lr}
\toprule
\textbf{Category} & \textbf{Proportion} \\
\midrule
chat & 4.00\% \\
code & 40.00\% \\
math & 54.00\% \\
ifeval & 2.00\% \\
\bottomrule
\end{tabular}
}
\caption{Normalized sampling mixture of the SFT data used for AR-to-Diffusion fine-tuning.}
\label{tab:sft_data_mixture}
\end{table}

\subsection{Multi-seed Evaluation}
\label{app:multiseed_sft_results}

We train the Qwen2.5-1.5B-Instruct variants with three independent random seeds for each $K$.
For each seed, we first average the evaluations over the final 10 checkpoints and then compute the mean and standard deviation across the three seeds.
We also report a six-task average that excludes GPQA, which is close to chance at this scale.
The complete per-seed results are reported in Table~\ref{tab:multiseed_sft_results}.

\begin{table*}[t]
\centering
\resizebox{\textwidth}{!}{
\begin{tabular}{cc|ccccccc|cc}
\toprule
$\boldsymbol{K}$ & \textbf{Seed} & \textbf{GSM8K} & \textbf{MATH} & \textbf{MMLU} & \textbf{GPQA} & \textbf{IFEval} & \textbf{MBPP} & \textbf{HumanEval} & \textbf{Avg.} & \textbf{Avg. w/o GPQA} \\
\midrule
\multirow{4}{*}{1}
& 32 & 70.34 & 41.70 & 51.96 & 25.96 & 59.87 & 49.73 & 40.93 & 48.64 & 52.42 \\
& 37 & 69.83 & 41.58 & 51.74 & 26.83 & 61.28 & 49.30 & 38.72 & 48.47 & 52.08 \\
& 42 & 69.70 & 41.02 & 51.69 & 25.22 & 62.36 & 47.43 & 43.60 & 48.72 & 52.63 \\
& Mean $\pm$ Std. & 69.96$_{\pm0.34}$ & 41.43$_{\pm0.36}$ & 51.80$_{\pm0.14}$ & 26.00$_{\pm0.81}$ & 61.17$_{\pm1.25}$ & 48.82$_{\pm1.22}$ & 41.08$_{\pm2.44}$ & 48.61$_{\pm0.13}$ & 52.38$_{\pm0.28}$ \\
\midrule
\multirow{4}{*}{2}
& 32 & 70.20 & 41.50 & 51.00 & 28.57 & 60.98 & 46.85 & 42.80 & 48.84 & 52.22 \\
& 37 & 69.35 & 40.80 & 51.66 & 26.47 & 59.45 & 50.54 & 42.13 & 48.63 & 52.32 \\
& 42 & 70.46 & 41.54 & 52.70 & 23.41 & 60.56 & 49.88 & 44.08 & 48.95 & 53.20 \\
& Mean $\pm$ Std. & 70.00$_{\pm0.58}$ & 41.28$_{\pm0.42}$ & 51.79$_{\pm0.86}$ & 26.15$_{\pm2.59}$ & 60.33$_{\pm0.79}$ & 49.09$_{\pm1.97}$ & 43.01$_{\pm0.99}$ & 48.81$_{\pm0.16}$ & 52.58$_{\pm0.54}$ \\
\midrule
\multirow{4}{*}{4}
& 32 & 68.51 & 40.60 & 51.31 & 27.66 & 59.30 & 46.61 & 42.06 & 48.01 & 51.40 \\
& 37 & 69.95 & 40.72 & 50.65 & 25.72 & 60.29 & 47.39 & 41.28 & 48.00 & 51.71 \\
& 42 & 69.87 & 40.87 & 51.61 & 27.46 & 59.85 & 44.98 & 43.11 & 48.25 & 51.72 \\
& Mean $\pm$ Std. & 69.44$_{\pm0.81}$ & 40.73$_{\pm0.14}$ & 51.19$_{\pm0.49}$ & 26.95$_{\pm1.07}$ & 59.81$_{\pm0.50}$ & 46.33$_{\pm1.23}$ & 42.15$_{\pm0.92}$ & 48.09$_{\pm0.14}$ & 51.61$_{\pm0.18}$ \\
\bottomrule
\end{tabular}
}
\caption{Three-seed downstream results for AR-to-Diffusion adaptation initialized from Qwen2.5-1.5B-Instruct. Each seed-level entry is averaged over the final 10 checkpoints; the ``Mean $\pm$ Std.'' rows report the mean and standard deviation across seeds.}
\label{tab:multiseed_sft_results}
\end{table*}

The independent runs show that $K=2$ provides comparable downstream quality to $K=1$.

\subsection{Extended \texorpdfstring{$K=1$}{K=1} Training}
To assess whether 6,000 optimizer steps are sufficient for the $K=1$ baseline to converge, we extend the original AR-to-Diffusion run to 10,000 steps.
The endpoint of the cosine learning-rate schedule is extended accordingly, while all other training settings remain unchanged.
For each training horizon, we report the mean and standard deviation across its final 10 consecutive checkpoints: steps 5,991--6,000 and 9,991--10,000, respectively.
Because only one training seed is extended, the reported standard deviations characterize variation across adjacent checkpoints rather than run-to-run uncertainty.

\begin{table*}[t]
\centering
\resizebox{\textwidth}{!}{
\begin{tabular}{c|ccccccc|c}
\toprule
\textbf{Steps} & \textbf{GSM8K} & \textbf{MATH} & \textbf{MMLU} & \textbf{GPQA} & \textbf{IFEval} & \textbf{MBPP} & \textbf{HumanEval} & \textbf{Avg.} \\
\midrule
6,000  & 69.70$_{\pm0.42}$ & 41.02$_{\pm0.27}$ & 51.69$_{\pm0.12}$ & 25.22$_{\pm0.43}$ & 62.36$_{\pm0.76}$ & 47.43$_{\pm0.67}$ & 43.60$_{\pm0.77}$ & 48.72 \\
10,000 & 70.93$_{\pm0.48}$ & 42.24$_{\pm0.20}$ & 50.67$_{\pm0.06}$ & 26.72$_{\pm0.40}$ & 60.14$_{\pm0.97}$ & 45.99$_{\pm0.70}$ & 43.66$_{\pm0.72}$ & 48.62 \\
\bottomrule
\end{tabular}
}
\caption{Downstream performance of the $K=1$ AR-to-Diffusion baseline at 6,000 and 10,000 optimizer steps. Each entry reports the mean and checkpoint-wise standard deviation over the final 10 consecutive checkpoints.}
\label{tab:extended_k1_training}
\end{table*}

Extending training from 6,000 to 10,000 steps leaves the seven-task average essentially unchanged, from 48.72 to 48.62.
These results suggest that the $K=1$ baseline has largely plateaued under the evaluated AR-to-Diffusion training recipe.

\end{document}